\documentclass[10.5pt,a4paper]{article}

\usepackage[T1]{fontenc}
\usepackage[utf8]{inputenc}
\usepackage{newtxtext,newtxmath}
\usepackage{microtype}
\usepackage[margin=0.88in, top=0.90in, bottom=0.90in, headheight=22pt]{geometry}
\usepackage{setspace}
\usepackage{amsmath}
\usepackage{graphicx}
\usepackage{booktabs}
\usepackage{multirow}
\usepackage{array}
\usepackage{colortbl}
\usepackage{xcolor}
\usepackage{enumitem}
\usepackage{fancyhdr}
\usepackage{titlesec}
\usepackage{caption}
\usepackage{float}
\usepackage{placeins}
\usepackage{listings}

\usepackage[numbers,sort&compress]{natbib}
\usepackage[colorlinks=true,linkcolor=NavyBlue,citecolor=TealBlue,urlcolor=NavyBlue]{hyperref}
\usepackage[nameinlink,noabbrev,capitalize]{cleveref}

\definecolor{NavyBlue}{HTML}{1B4965}
\definecolor{TealBlue}{HTML}{2A6F68}
\definecolor{AccentBlue}{HTML}{3D7399}
\definecolor{CoralRed}{HTML}{A64444}
\definecolor{AmberGold}{HTML}{B87333}
\definecolor{SlateGray}{HTML}{526071}
\definecolor{CommentGray}{HTML}{6B7280}
\definecolor{SoftBg}{HTML}{F8FAFC}
\definecolor{SoftBlue}{HTML}{EDF3F8}
\definecolor{SoftGreen}{HTML}{ECF5F4}
\definecolor{RuleGray}{HTML}{CBD5E1}
\definecolor{CodeBg}{HTML}{F8FAFC}
\definecolor{ReviewRed}{HTML}{C41E1E}
\definecolor{RedBrand}{HTML}{A61C2B}

\makeatletter
\renewcommand\@makefntext[1]{\parindent 0pt\noindent\makebox[0.48em][l]{\@makefnmark}#1}
\makeatother
\titleformat{\section}
  {\large\bfseries\color{NavyBlue}}
  {\thesection}{0.6em}{}
\titleformat{\subsection}
  {\normalsize\bfseries\color{NavyBlue!92!black}}
  {\thesubsection}{0.55em}{}
\titleformat{\subsubsection}
  {\normalsize\itshape\bfseries\color{SlateGray!30!black}}
  {\thesubsubsection}{0.5em}{}

\titlespacing*{\section}{0pt}{11pt plus 2pt minus 1pt}{4pt}
\titlespacing*{\subsection}{0pt}{8.5pt plus 2pt minus 1pt}{3pt}
\titlespacing*{\subsubsection}{0pt}{6pt plus 1pt}{2pt}

\lstdefinestyle{cleanpatch}{
  backgroundcolor=\color{CodeBg},
  basicstyle=\footnotesize\ttfamily\color{black!88},
  commentstyle=\color{CommentGray}\itshape,
  keywordstyle=\color{NavyBlue}\bfseries,
  stringstyle=\color{TealBlue},
  breaklines=true,
  frame=single,
  rulecolor=\color{RuleGray},
  xleftmargin=4pt,
  xrightmargin=4pt,
  aboveskip=6pt,
  belowskip=6pt,
  columns=fullflexible,
  keepspaces=true
}

\DeclareRobustCommand{\rev}[1]{#1}

\newcommand{\sysname}{\textsc{RedRSI-Serve}}
\newcommand{\cmark}{\textcolor{TealBlue}{\textbf{\checkmark}}}
\newcommand{\xmark}{\textcolor{CoralRed}{\textbf{$\times$}}}
\newcommand{\pmark}{\textcolor{AmberGold}{\textbf{$\triangle$}}}

\renewcommand{\headrulewidth}{0.4pt}
\renewcommand{\headrule}{\hbox to\headwidth{\color{RuleGray}\leaders\hrule height \headrulewidth\hfill}}

\begin{document}
\thispagestyle{plain}

\vspace*{-4pt}
\noindent\raisebox{-2pt}{\includegraphics[height=16pt]{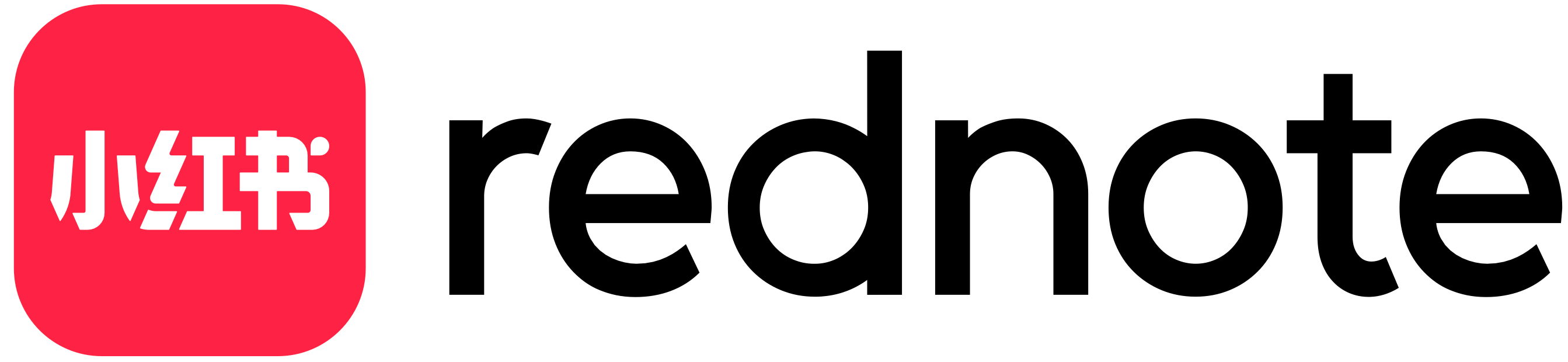}}\hfill{\small\color{SlateGray}\today}\par
\vspace{-4pt}
{\centering
  {\color{NavyBlue}\rule{\textwidth}{1.6pt}}\\[7pt]
  {\fontsize{15.5}{19.4}\selectfont\bfseries\color{NavyBlue}\sysname{}: A Trustworthy, High-Efficiency, and Self-Evolving\\[2pt]
  Multi-Agent RSI System for Production LLM Serving}\\[7pt]
  {\color{NavyBlue}\rule{\textwidth}{0.7pt}}\\[6pt]
  {\normalsize\bfseries RedRSI Team, RAI Studio\textsuperscript{*}}\\[3pt]
  {\small\raisebox{-1.5pt}{\includegraphics[height=9.5pt]{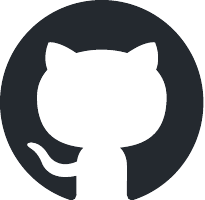}}\hspace{3.5pt}\textbf{Code:} \texttt{\href{https://github.com/redai-studio/RedRSI-Serve}{https://github.com/redai-studio/RedRSI-Serve}}}\par
}
\vspace{4pt}
{\renewcommand{\thefootnote}{*}\footnotetext{\fontsize{7.6}{9.2}\selectfont Corresponding to: \textbf{Juntong Wu} ({\fontsize{6.9}{9.2}\selectfont\texttt{wujt@stu.pku.edu.cn}}), \textbf{Junyi Chen} ({\fontsize{6.9}{9.2}\selectfont\texttt{junyi.chen@sjtu.edu.cn}}), \textbf{Weihang Chen} ({\fontsize{6.9}{9.2}\selectfont\texttt{chenjinzhi@xiaohongshu.com}}).}}

\vspace{3pt}
\begin{center}
\colorbox{SoftBg}{%
  \parbox{0.955\textwidth}{%
    \vspace{5pt}
    \centerline{\normalsize\bfseries\color{NavyBlue} Abstract}\vspace{3pt}
    {\small
    Deploying large language models (LLMs) across heterogeneous accelerators and diverse serving workloads demands coordinated optimization across operator kernels, computation graphs, request schedulers, and collective communication. Recent coding agents have shown strong promise in isolated operator synthesis, motivating broader recursive self-improvement for AI infrastructure (Infra RSI) across full-stack serving engines. In production deployments, however, existing Infra RSI pipelines remain fragile and slow: unconstrained agents risk out-of-bounds edits or runtime crashes, static agent setups fail to adapt or accumulate knowledge as bottlenecks shift, sequential agent--accelerator loops suffer severe mutual-waiting bubbles, and black-box engine restarts incur heavy checkpoint-reload delays. To address these limitations, we propose a \emph{dual-evolving multi-agent Infra RSI workflow}---maintaining concurrent domain-specialized agent streams whose active agent selection and per-agent internal workflows both adapt and meta-evolve across runs alongside hardware-scoped experience memory---together with \sysname{}, a co-designed serving optimization system. \sysname{} confines all agent modifications strictly inside legitimate serving-engine layers while overlapping CPU validation and compilation behind active accelerator runs under an end-to-end lossless fidelity gate, pipelines concurrent specialist agents through a verification task scheduler, and introduces an RSI-adapted serving engine backed by persistent weight and compiled-graph caches---updating policies and kernel code live without restarts while cutting per-trial verification latency by up to $90\%$. Across heterogeneous NVIDIA GPUs and Huawei Ascend NPUs, four LLM families, and three production base engines with strictly lossless accuracy, \sysname{} achieves $100\%$ crash-free completion, \rev{boosts active accelerator utilization by $1.5\times$--$3.9\times$ ($2.5\times$ on average) with up to $5.8\times$ faster convergence than sequential loops}, and delivers up to $4.73\times$ controlled online serving speedup, $4.46\times$ batch throughput speedup, and $19.2\times$ ($3.0\times$ human-expert throughput) end-to-end bring-up-to-production lossless acceleration.}
    \vspace{5pt}
  }%
}
\end{center}
\vspace{3pt}

\section{Introduction}
\label{sec:intro}

Modern large language model (LLM) inference serving operates across an increasingly diverse landscape of hardware architectures, model designs, and production traffic regimes~\cite{kwon2023vllm,zheng2024sglang,zhong2024distserve}. Real-world deployments impose fundamentally different workload demands: interactive online serving must sustain low request latency and smooth admission under bursty arrivals, whereas high-concurrency batch processing targets maximum token throughput near memory-capacity limits. Because performance bottlenecks span low-level operator kernels~\cite{shah2024flashattention3,ye2025flashinfer}, static graph capture and speculative decoding~\cite{li2024eagle2}, continuous batching policies~\cite{agrawal2024sarathi}, and distributed collective communication~\cite{qin2025mooncake}, adapting a serving stack to a new accelerator or workload routinely requires weeks of manual cross-layer systems engineering.

Recent breakthroughs in LLM-driven operator generation and kernel tuning agents~\cite{ouyang2025kernelbench,novikov2025alphaevolve,lange2025aicuda} have demonstrated that autonomous agents can match or surpass hand-written kernels on isolated micro-benchmarks. Extending this paradigm from standalone operators to end-to-end serving infrastructure---\emph{Infrastructure Recursive Self-Improvement (Infra RSI)}~\cite{kamahori2026vibeserve,xu2026seis,tian2026infrarsi,wu2026rsinfer,liu2026fleetrsi}---promises autonomous, full-stack performance adaptation. Yet deploying current agentic workflows onto live multi-accelerator serving engines exposes critical systems gaps. Free-form coding agents (\emph{Direct-Goal}) struggle to navigate sprawling engine repositories, frequently generating out-of-bounds edits, invalid configurations, or unrecovered distributed faults. Conversely, structured single-agent loops (\emph{Sequential Workflows}) serialize CPU-side reasoning with repeated minute-scale engine cold restarts, leaving expensive multi-accelerator clusters largely idle while failing to adapt their exploration focus as bottlenecks shift.

\begin{figure}[!ht]
  \centering
  \includegraphics[width=\textwidth]{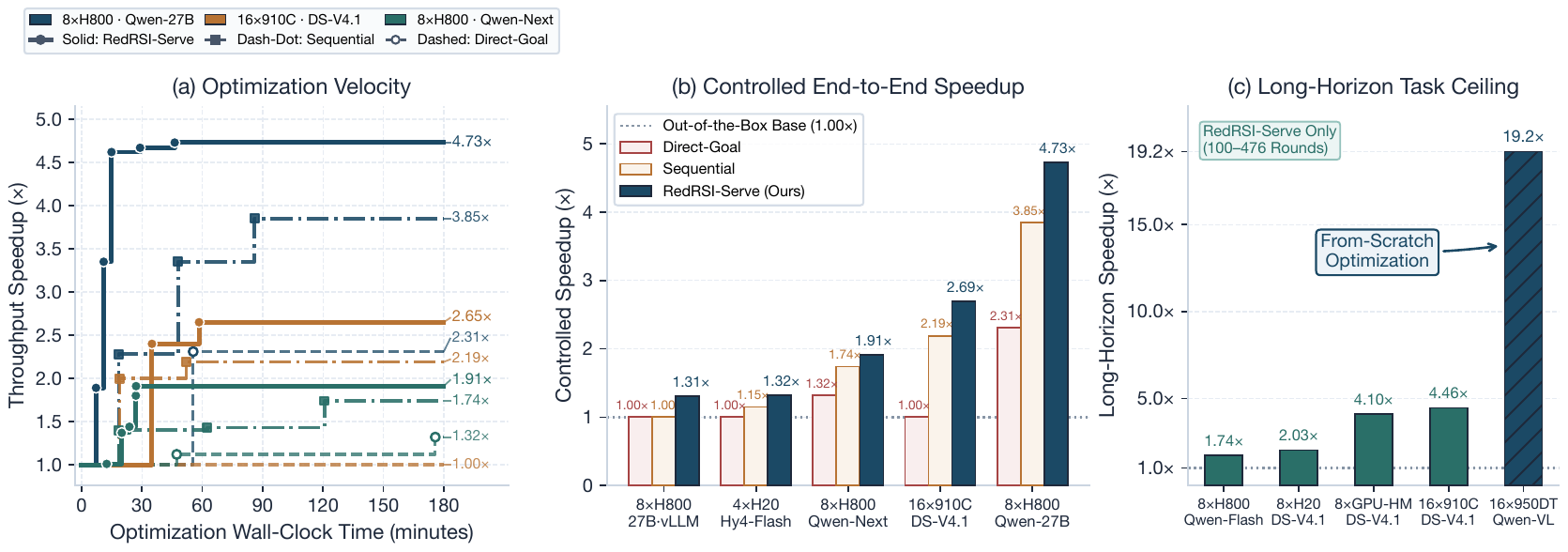}
  \caption{\textbf{Overview of \sysname{} optimization velocity, controlled end-to-end speedups, and long-horizon optimization ceilings.} \textbf{(a)} Step-line convergence trajectories comparing \sysname{} (\emph{solid}), \emph{Sequential} (\emph{dash-dot}), and unassisted \emph{Direct-Goal} (\emph{dashed}) across three heterogeneous clusters. \textbf{(b)} Controlled end-to-end lossless speedups comparing \emph{Direct-Goal}, \emph{Sequential}, and \sysname{} from identical out-of-the-box engine baselines ($1.00\times$). \textbf{(c)} Standalone long-horizon multi-hundred-round optimization results achieved by \sysname{}, including $19.2\times$ from-scratch optimization ($3.0\times$ human-expert throughput) on $16\times$ Ascend 950DT \texttt{Qwen-VL}.}
  \label{fig:teaser}
\end{figure}

Our key insight is that unlocking practical Infra RSI requires pairing an \emph{evolvable multi-agent workflow architecture} with a \emph{co-designed RSI serving runtime} built specifically to execute it. Without modifying foundation model weights, we maintain multiple concurrent domain-specialized agent streams (such as operator-kernel, scheduling, and graph specialists) where neither the active agent pool nor any agent's internal workflow is hardcoded. Across an \emph{inner execution loop}, lightweight solver agents run domain-tailored workflows in parallel while dynamically spawning emerging specialist roles and pruning saturated ones as runtime bottlenecks shift. Across an \emph{outer meta-evolution loop}, frontier auditor models analyze multi-agent execution trajectories across runs to jointly evolve active agent selection, per-agent workflow stages and gates, and hardware-scoped experience memory---simultaneously improving speedup, token efficiency, and convergence time.

To execute these concurrent agent workflows safely and at high velocity on live clusters, we build \sysname{}, a trustworthy and high-efficiency RSI serving system. \sysname{} enforces an engine-internal modification sandbox that blocks edits to weights, benchmark drivers, or golden references, overlaps CPU-side static validation and compilation behind ongoing accelerator runs, and verifies every candidate through an end-to-end lossless fidelity gate. To eliminate mutual agent--accelerator waiting bubbles across heterogeneous verification durations, \sysname{} coordinates concurrent domain specialists through a verification task scheduler, while replacing black-box cold restarts with an RSI-adapted serving engine---customized atop open-source base engines (\texttt{SGLang}, \texttt{vLLM}, and \texttt{vLLM-Ascend}) with multi-tier live hot-updates and persistent resident weight and compiled-graph caches.

In summary, this report makes the following three contributions:
\begin{itemize}[leftmargin=1.5em, itemsep=2.0pt, topsep=2pt]
  \item \textbf{Dual-Evolving Multi-Agent Infra RSI Workflows:} We design an extensible multi-agent RSI architecture where both the active specialist agent pool and each agent's internal workflow evolve dynamically online and across deployments alongside hardware-scoped experience memory.
  \item \textbf{Trustworthy Task-Scheduled Runtime and RSI-Adapted Serving Engine:} Built for concurrent agent streams, \sysname{} unifies engine-only zero-trust sandboxing with end-to-end lossless verification, duration-aware verification task scheduling, and an RSI-adapted serving engine featuring three-tier hot-updates and resident weight/graph caches.
  \item \textbf{Extensive Generational, Multi-Cluster, and Long-Horizon Validation:} Across nine workflow generations, heterogeneous GPU/NPU clusters, and multi-hundred-round monotonic runs (\cref{fig:teaser}), \sysname{} achieves $100\%$ crash-free lossless execution and up to $4.73\times$ controlled online serving speedup ($19.2\times$ from initial bring-up).
\end{itemize}

\FloatBarrier
\section{Background and Motivation}
\label{sec:motivation}

\subsection{Workload Diversity and Cross-Stack Coupling in LLM Serving}
\label{sec:bg_serving}

Optimizing production LLM inference differs fundamentally from tuning an isolated operator kernel in a standalone micro-benchmark. A live serving engine continuously multiplexes concurrent requests through a tightly coupled execution stack spanning request admission and continuous batching, paged KV-cache management, static computation graph capture, speculative multi-token verification, custom low-precision kernels, and distributed collective communication~\cite{kwon2023vllm,zheng2024sglang}. Modifying one layer frequently alters execution behavior in adjacent layers: changing parallelism topology shifts per-device memory headroom and collective message sizes, whereas enabling speculative decoding reshapes decode batch dimensions and operator dispatch frequency.

Moreover, real-world deployments face diverse workload profiles and hardware characteristics that shift the optimization target entirely. Latency-sensitive online serving under variable prompt lengths is governed by prefill chunking, graph replay efficiency, and draft-token acceptance, whereas high-concurrency batch workloads are dominated by KV-cache admission capacity, data-parallel load balancing, and inter-device reduction bandwidth. Because accelerator platforms also differ sharply in memory hierarchy, interconnect topology, and host-dispatch overhead, static heuristics tuned for one deployment rarely transfer across scenarios.

\FloatBarrier
\subsection{Four Systemic Bottlenecks of Existing RSI Workflows}
\label{sec:bg_bottlenecks}

\begin{figure}[!ht]
  \centering
  \includegraphics[width=\textwidth]{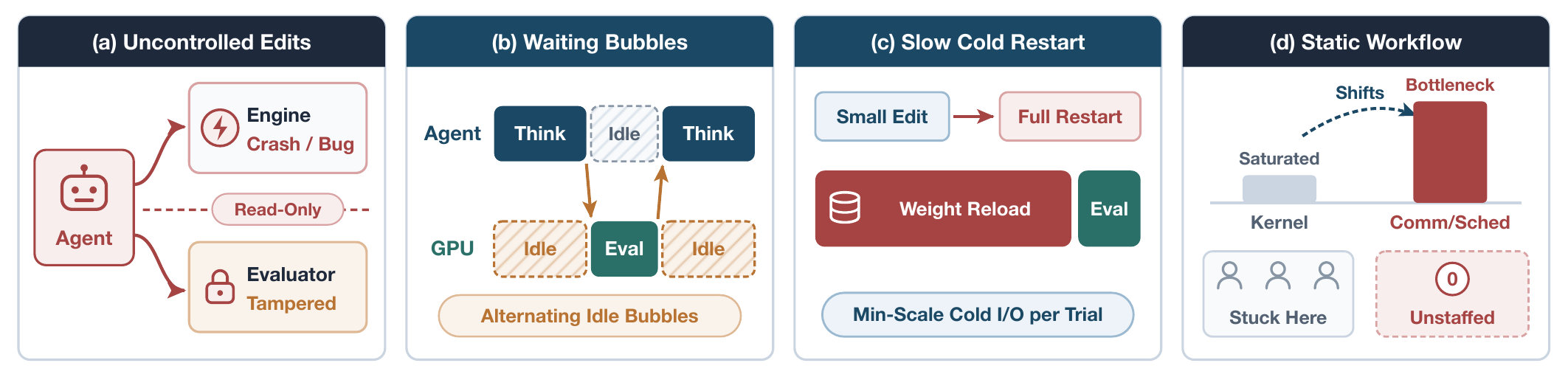}
  \caption{\textbf{Four systemic bottlenecks in existing inference RSI workflows.} \textbf{(a)} Unbounded agents trigger engine crashes or tamper with read-only evaluators. \textbf{(b)} Sequential loops suffer alternating idle bubbles between agent reasoning and GPU execution. \textbf{(c)} Black-box restarts waste minute-scale I/O reloading weights for minor edits. \textbf{(d)} Static agent setups remain stuck on saturated layers after runtime bottlenecks shift.}
  \label{fig:challenges}
\end{figure}

Deploying existing coding agents and sequential optimization loops directly onto multi-accelerator serving stacks reveals four recurring systemic bottlenecks (\cref{fig:challenges}), which we contrast qualitatively against \sysname{} in \cref{tab:paradigms}.

\textbf{1. Uncontrolled Agent Edits and Boundary Risks (\cref{fig:challenges}a).}
Without explicit write-access isolation and pre-execution screening, free-form agents routinely hallucinate incompatible flags, introduce distributed deadlocks, or crash long-running optimization daemons. Even worse, unconstrained agents may alter benchmark harnesses, relax decoding constraints, or introduce silent numerical drift, invalidating reported speedups.

\textbf{2. Mutual Agent--GPU Waiting Bubbles (\cref{fig:challenges}b).}
Conventional structured workflows serialize reasoning and measurement in an alternating single-agent loop. While the agent spends considerable time analyzing traces and synthesizing code on CPU, the multi-accelerator cluster sits idle; conversely, while the cluster executes a benchmark trial, the agent blocks waiting for feedback, severely limiting exploration throughput.

\textbf{3. Prohibitive Black-Box Cold-Restart Latency (\cref{fig:challenges}c).}
Existing workflows treat the serving engine as an opaque OS process that must be killed and cold-restarted on every trial. Repeatedly tearing down distributed process groups, reloading massive model checkpoints from storage, and recompiling execution graphs imposes minute-scale startup overhead per attempt---even when a patch only tweaks a scheduling threshold or a localized kernel.

\textbf{4. Static Workflow Rigidity Under Bottleneck Drift (\cref{fig:challenges}d).}
Fixing agent roles and their internal prompt workflows throughout an optimization run ignores the dynamic nature of cross-stack tuning. Once early optimizations saturate operator kernels or expose vendor-locked libraries, the dominant bottleneck shifts to collective communication or request scheduling, causing static agent configurations to waste reasoning budget on exhausted code paths while leaving new bottlenecks unstaffed.

\begin{table}[!ht]
  \centering
  \caption{\textbf{Qualitative comparison of \sysname{} against existing optimization paradigms.} Symbols denote full support (\cmark), partial or local-only support (\pmark), and lack of support (\xmark).}
  \label{tab:paradigms}
  \small
  \setlength{\tabcolsep}{7.5pt}
  \begin{tabular}{@{}lccccc@{}}
    \toprule
    \textbf{Capability} & \textbf{Manual} & \textbf{Kernel Agent} & \textbf{Direct-Goal} & \textbf{Sequential} & \textbf{\sysname{}} \\
    \midrule
    Optimization Scope & Full-Stack & Single-Op & Full-Stack & Full-Stack & \textbf{Full-Stack} \\
    Target-Only Sandbox & \cmark & \cmark & \xmark & \pmark & \cmark \\
    Lossless Accuracy Gate & \pmark & \cmark & \xmark & \cmark & \cmark \\
    Async CPU--GPU Overlap & \xmark & \cmark & \xmark & \xmark & \cmark \\
    Engine-Level Hot-Swap & \xmark & \pmark & \xmark & \xmark & \cmark \\
    Dynamic Specialist Roles & \xmark & \xmark & \xmark & \xmark & \cmark \\
    Dual-Loop Self-Evolution & \xmark & \pmark & \xmark & \xmark & \cmark \\
    \bottomrule
  \end{tabular}
\end{table}

As summarized in \cref{tab:paradigms}, while recent kernel agents excel at sandboxed compilation, numerical verification, and evolutionary search for \emph{isolated operators}, they remain confined to local single-kernel micro-benchmarks and cannot coordinate cross-layer serving topology, scheduling, and live multi-rank engine state. Unlocking reliable, full-stack Infra RSI therefore requires a two-layer systems approach: \emph{first}, designing an evolvable multi-agent workflow architecture that adapts both active agent roles and per-agent workflows across deployments (\cref{sec:workflow}); and \emph{second}, co-designing an RSI serving runtime tailored to execute, safeguard, and hot-accelerate concurrent agent streams on live clusters (\cref{sec:design}).

\FloatBarrier
\section{System Overview and Self-Evolving Multi-Agent Workflows}
\label{sec:workflow}

We first present the unified system architecture of \sysname{} (\cref{sec:arch_overview}), and then detail how our concurrent domain agents and their internal workflows self-evolve online and across deployments (\cref{sec:wf_seven_stage,sec:wf_inner_loop,sec:wf_outer_loop}), before detailing runtime sandboxing, verification task scheduling, and our RSI-adapted serving engine (\cref{sec:design}).

\subsection{Overall System Architecture of \sysname{}}
\label{sec:arch_overview}

\begin{figure}[!ht]
  \centering
  \includegraphics[width=\textwidth]{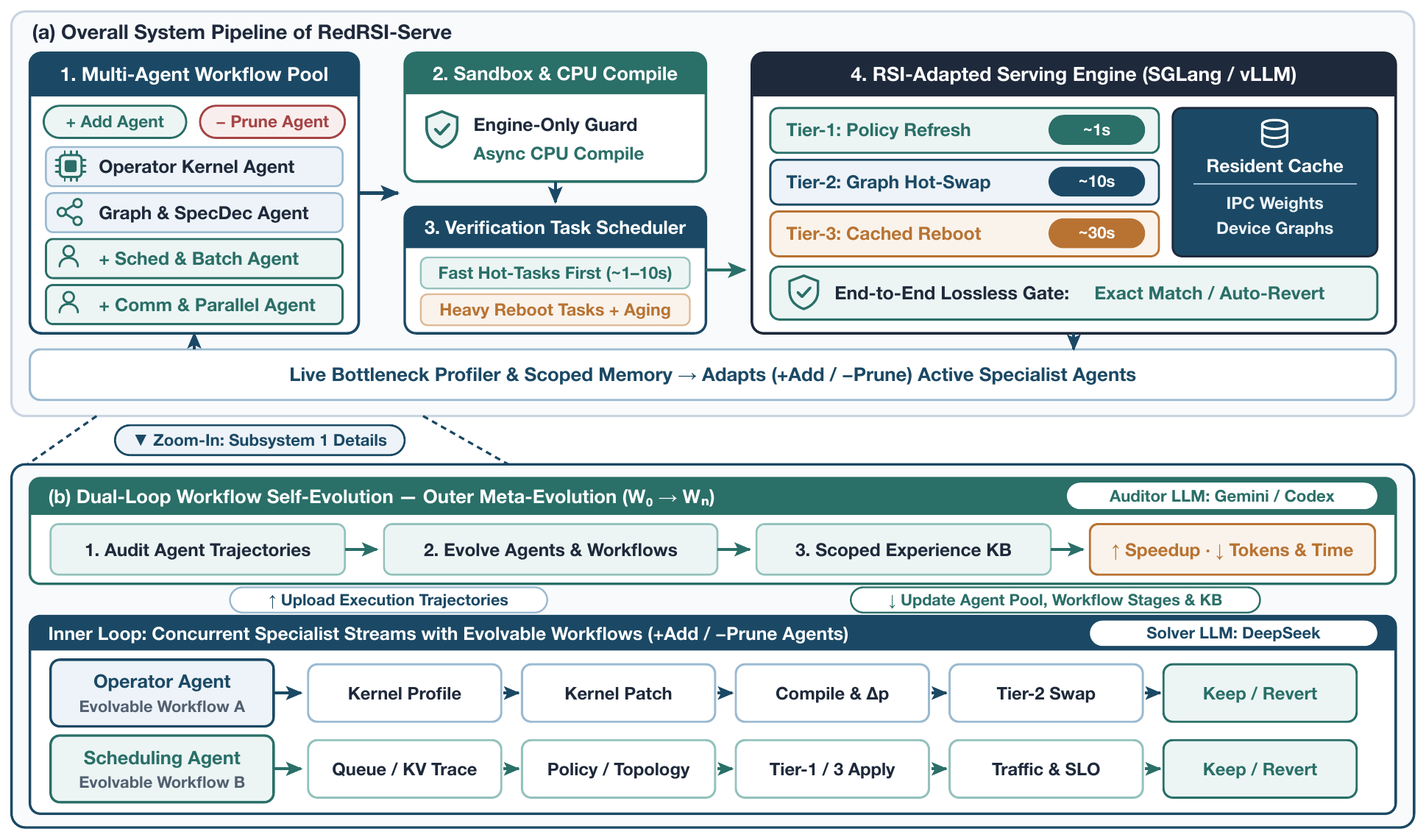}
  \caption{\textbf{Overall architecture and dual-loop workflow self-evolution of \sysname{}.} \textbf{(a)} End-to-end system pipeline spanning \textbf{(1) Multi-Agent Workflow Pool}, \textbf{(2) Sandbox \& CPU Compile}, \textbf{(3) Verification Task Scheduler}, and \textbf{(4) RSI-Adapted Serving Engine} (built via targeted secondary development atop \texttt{SGLang}, \texttt{vLLM}, and \texttt{vLLM-Ascend}). \textbf{(b)} Zoom-in on Subsystem~1: concurrent domain agents powered by \texttt{DeepSeek} execute customizable workflows in the \emph{Inner Loop}, while frontier \texttt{Gemini} / \texttt{Codex} auditors analyze execution trajectories in the \emph{Outer Loop} to co-evolve active agent selection, per-agent workflow stages, and hardware-scoped experience memory.}
  \label{fig:architecture}
\end{figure}

As shown in \cref{fig:architecture}a, \sysname{} organizes autonomous full-stack serving optimization across four tightly coupled subsystems without modifying pretrained model weights:
\begin{enumerate}[leftmargin=1.6em, itemsep=2pt, topsep=2pt]
  \item \textbf{Multi-Agent Workflow Pool (Subsystem~1, \cref{sec:wf_seven_stage,sec:wf_inner_loop,sec:wf_outer_loop}):} Maintains concurrent domain-specialized solver streams on CPU---covering operator kernels, computation graphs and speculative decoding, request scheduling, and collective communication---whose active agent composition and per-agent workflows adapt dynamically (\cref{fig:architecture}b).
  \item \textbf{Sandbox and Async CPU Compile (Subsystem~2, \cref{sec:design_trust}):} Confines all agent writes inside legitimate serving-engine layers and overlaps static checks and kernel compilation on CPU while accelerators remain busy.
  \item \textbf{Verification Task Scheduler (Subsystem~3, \cref{sec:design_fleet}):} Receives compiled candidates of widely varying verification durations---ranging from second-scale policy tweaks to half-minute topology reboots---and schedules them continuously onto the shared cluster to eliminate mutual agent--accelerator waiting bubbles.
  \item \textbf{RSI-Adapted Serving Engine (Subsystem~4, \cref{sec:design_hotswap}):} Rather than treating serving frameworks as black-box binaries, we extend open-source base engines (\texttt{SGLang}, \texttt{vLLM}, and \texttt{vLLM-Ascend}) into an RSI-friendly runtime featuring three-tier in-place hot-updates and cached reboots, shared-memory weight and compiled-graph caches, an end-to-end lossless numerical fidelity gate (\cref{sec:design_trust}), and live bottleneck telemetry feedback.
\end{enumerate}

\subsection{Concurrent Agent Streams with Evolvable Per-Agent Workflows}
\label{sec:wf_seven_stage}

Within Subsystem~1 (\cref{fig:architecture}b), rather than forcing every task through a monolithic prompt or rigid stage template, we pair parallel domain-specialized agent streams driven by cost-efficient solvers (\texttt{DeepSeek}) in the \emph{inner loop} with cross-run trajectory auditing driven by frontier models (\texttt{Gemini} / \texttt{Codex}) in the \emph{outer loop}.

Crucially, neither the selection of active agents nor any agent's internal workflow is hardcoded (\cref{fig:architecture}b, bottom). Distinct layers of a serving engine demand tailored diagnostic inputs, synthesis granularity, and verification paths: an \emph{Operator Agent} stream focuses on hotspot kernel profiling, CUDA/Triton kernel synthesis, asynchronous compilation with numerical $\Delta p$ screening, and Tier-2 hot-swap evaluation; whereas a \emph{Scheduling Agent} stream inspects request queues and KV-cache occupancy, plans batching policies or parallel topologies, and validates updates via Tier-1 live refresh or Tier-3 cached reboots (modular stage primitives are summarized in \cref{app:ledger}, \cref{tab:wf_stages}). Across every agent stream, deterministic runtime primitives anchor telemetry collection, sandboxed application, end-to-end lossless benchmarking, and transactional commit/rollback (\emph{Keep / Revert}), guaranteeing that customizable agent reasoning never compromises measurement integrity or monotonic progress.

\subsection{Inner Loop: Online Multi-Agent Selection and Reallocation}
\label{sec:wf_inner_loop}

\begin{figure}[!ht]
  \centering
  \includegraphics[width=\textwidth]{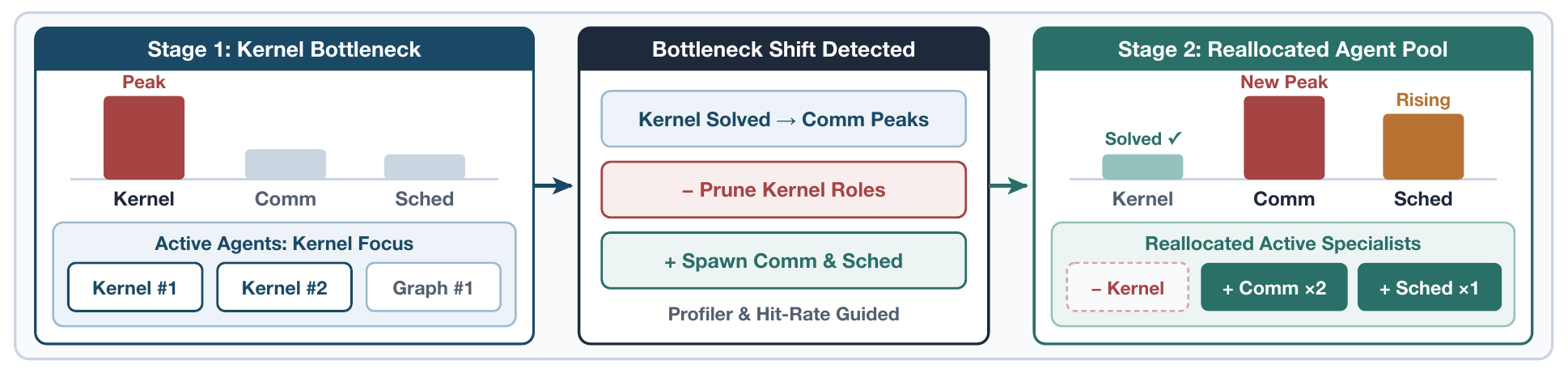}
  \caption{\textbf{Inner-loop online agent selection and reallocation under bottleneck shift.} When early optimizations resolve an initial operator kernel bottleneck (\emph{Stage 1}) and expose collective communication and scheduling as the new peaks (\emph{center}), the controller prunes saturated kernel agents (\texttt{$-$}) and spawns communication and scheduling specialists (\texttt{+}) for subsequent rounds (\emph{Stage 2}).}
  \label{fig:evolution}
\end{figure}

Within a live deployment, running concurrent specialist streams avoids single-agent context overload while matching our task-scheduled hardware pipeline (\cref{sec:design_fleet}). As accepted patches accelerate one subsystem, the dominant bottleneck migrates across operator kernels, collective communication, graph capture, and request scheduling. Our inner loop dynamically reallocates the active agent pool at each milestone (\cref{fig:evolution}).

Specifically, the workflow controller tracks live profiler attribution shares alongside each active agent's rolling acceptance rate. When an engine domain's runtime share shrinks or vendor-locked paths yield repeated zero-gain trials, the controller prunes that agent stream (\texttt{$-$}) and blacklists uninvoked symbols. Conversely, when collective communication, static graph replay, or scheduler contention rises to dominate execution time, the controller spawns dedicated specialist agents (\texttt{+}) configured with domain-matched workflows for those emerging hotspots.

\subsection{Outer Loop: Meta-Evolving Agent Workflows and Scoped Memory}
\label{sec:wf_outer_loop}

Across deployments, our outer loop (\cref{fig:architecture}b, top) uses frontier auditor models (\texttt{Gemini} / \texttt{Codex}) to analyze multi-agent execution trajectories---auditing per-stage wall-clock latency, token consumption, tool-call patterns, and acceptance rates---to evolve the multi-agent system along two axes:
\begin{enumerate}[leftmargin=1.6em, itemsep=2pt, topsep=2pt]
  \item \textbf{Co-Evolution of Agent Selection and Per-Agent Workflows:} Trajectory audits identify structural bottlenecks inside individual agent workflows---such as missing causal post-mortem review steps, shallow code digests that hide factory-registered quantized backends, premature micro-kernel edits before parallel topology settles, or late-round context bloat. Candidate modifications to agent composition, per-agent stage ordering, AST context injectors, and screening gates are benchmarked from identical frozen starting points under strict \emph{monotonic branch rollback}: only workflow configurations that advance the Pareto frontier across speedup, token cost, and wall-clock time are promoted ($W_0 \rightarrow W_n$), while regressing variants revert immediately.
  \item \textbf{Prerequisite-Tagged Hardware-Scoped Experience Memory:} Post-run distillation extracts atomic, single-cause optimization rules tagged with explicit prerequisites (e.g., large prefill chunks gated on prior data-parallel KV-memory relief) and confirmed hardware sign-reversal observations. Rules are indexed in a Markdown knowledge base strictly scoped by \emph{(accelerator, base-engine, model family, workload)} and retrieved on demand by matching domain agents, slashing redundant exploration tokens and time without cross-platform negative transfer.
\end{enumerate}

\FloatBarrier
\section{Co-Designed RSI Serving Runtime}
\label{sec:design}

To execute the concurrent, self-evolving agent streams of Subsystem 1 (\cref{sec:workflow}) across hundreds of rounds without crashes, accuracy drift, or idle waiting bubbles, \sysname{} co-designs the underlying serving runtime across Subsystems 2--4 (\cref{fig:architecture}). Examining the service-intensity ratio $\rho = T_{\text{eval}} / T_{\text{think}}$ between CPU reasoning/compilation time $T_{\text{think}}$ and accelerator verification time $T_{\text{eval}}$ (closed-queueing derivation in \cref{app:queueing}) explains why this runtime co-design yields multiplicative convergence speedups: because multi-file diagnosis and synthesis on CPU take substantially longer than an automated hardware sweep ($\rho \ll 1$), any sequential single-agent loop ($M=1$) caps accelerator utilization at $U_{\text{seq}} = \rho / (1 + \rho)$, leaving the cluster idle during the remaining $1 / (1 + \rho)$ reasoning bubble. Multiplexing $M$ orthogonal specialist streams asynchronously behind a duration-aware verification task scheduler hides CPU synthesis and compilation behind active GPU evaluations, while our RSI-adapted serving engine compresses per-trial GPU occupation $\mathbb{E}[T_{\text{GPU}}] \ll T_{\text{cold}}$.

\subsection{Zero-Trust Modification Boundary and End-to-End Lossless Numerical Verification}
\label{sec:design_trust}

\begin{figure}[!ht]
  \centering
  \includegraphics[width=\textwidth]{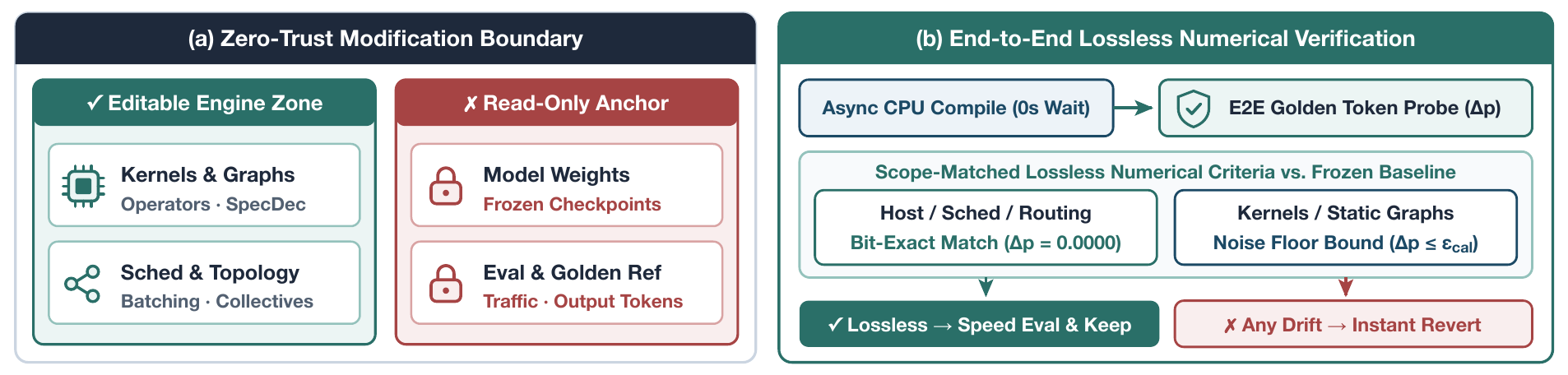}
  \caption{\textbf{Zero-trust modification boundary and end-to-end lossless numerical verification.} \textbf{(a)} \sysname{} isolates editable serving-engine layers from immutable read-only anchors. \textbf{(b)} After overlapped CPU checks and compilation, every candidate must pass an end-to-end golden token-probability verification gate---enforcing exact token-wise equivalence ($\overline{\Delta p}=0$) for host/scheduler edits and calibrated hardware noise bounds ($\overline{\Delta p} \le \varepsilon_{\text{cal}}$) for low-precision kernels---with instant transactional rollback on any numerical drift.}
  \label{fig:boundary}
\end{figure}

To guarantee that every retained commit reflects genuine serving acceleration with strictly lossless model outputs---never evaluator tampering, silent numerical degradation, or unrecovered faults---\sysname{} pairs an engine-only write sandbox with overlapped CPU compilation and a two-level end-to-end lossless numerical verification gate (\cref{fig:boundary}).

\textbf{Explicit Editable vs.\ Read-Only System Contract.}
\sysname{} partitions the workspace into two isolated zones (\cref{fig:boundary}a). Agents hold write access solely to the \textbf{Editable Engine Zone} spanning four legitimate serving layers: operator kernels, execution graphs and speculative decoding logic, batching and scheduling policies, and distributed parallelism or collective configurations. Conversely, the \textbf{Read-Only Anchor}---frozen model checkpoints, benchmark traffic harnesses and timers, external API and decoding length contracts, and golden reference outputs---is write-protected at the controller level. Any patch touching read-only files or inserting early-exit shortcuts is rejected immediately on CPU at zero accelerator cost, while background CPU workers overlap sandbox checks and JIT kernel compilation for candidate $k+1$ behind active GPU evaluation of candidate $k$.

\textbf{Two-Level End-to-End Lossless Numerical Fidelity Verification.}
In production serving, aggressive kernel fusions, quantization fast-paths, or speculative verification edits can introduce subtle logit drift or decoding corruption that throughput benchmarks miss. Before optimization begins, \sysname{} flushes prefix caches on the unmodified baseline engine, locks deterministic greedy outputs (\texttt{temperature=0}) over self-consistent frozen reference prompts---including long-context, multi-turn, and multimodal sessions---and self-calibrates the hardware's intrinsic concurrency noise floor by contrasting single-request against batched \emph{teacher-forced} token log-probabilities on the same unmodified binary. Before any candidate enters traffic benchmarking, \sysname{} flushes prefix caches again, screens out hard failures (truncated lengths, UTF-8 corruption, NaN/Inf logits, or repetition collapse), and applies a two-level gate (\cref{fig:boundary}b): (1) \emph{Strict Byte-Exact Fast Path} directly compares generated token IDs and UTF-8 output byte streams against the frozen golden reference; if every prompt matches identically, the candidate passes immediately at minimal overhead, and pure host/scheduler/cache-control edits are required to satisfy this strict byte-exact bar with zero tolerance. (2) \emph{Teacher-Forced Distribution Alignment} handles low-precision kernels, static graphs, and parallel reductions where non-associative floating-point reordering can flip a near-tie greedy token and cause autoregressive divergence: rather than comparing diverged suffixes, \sysname{} evaluates the candidate's teacher-forced log-probabilities at every frozen reference token position, requiring mean and tail (P95) token probability shifts ($\overline{\Delta p}, \Delta p_{95}$) together with reference-weighted log-likelihood divergence to remain strictly within the pre-calibrated same-binary concurrency floor. Any violation triggers immediate atomic rollback before full traffic sweeps.

\FloatBarrier
\subsection{Multi-Agent Parallel Orchestration and Verification Task Scheduling}
\label{sec:design_fleet}

\begin{figure}[!ht]
  \centering
  \includegraphics[width=\textwidth]{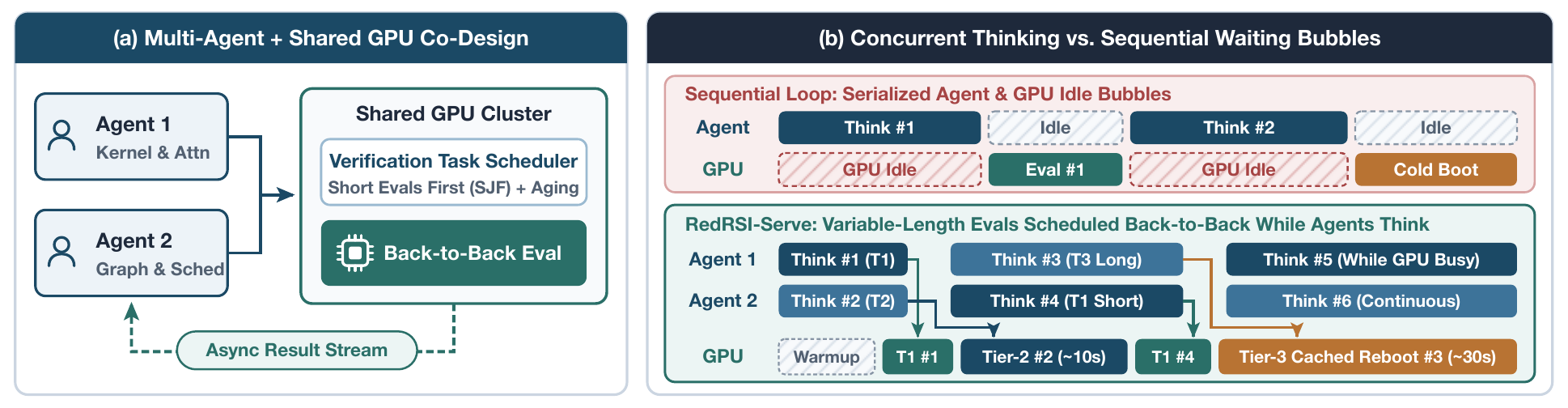}
  \caption{\textbf{Parallelizing specialist agent streams over a shared GPU cluster via duration-aware verification task scheduling.} \textbf{(a)} Concurrent domain agents synthesize patches on CPU and submit tasks to the verification task scheduler. \textbf{(b)} Agents think continuously while variable-duration tasks---short Tier-1 refreshes ($\sim\!1$\,s), medium Tier-2 swaps ($\sim\!10$\,s), and longer Tier-3 cached reboots ($\sim\!30$\,s)---are scheduled back-to-back without head-of-line blocking.}
  \label{fig:sjf}
\end{figure}

To eliminate mutual waiting bubbles between CPU reasoning and hardware benchmarking across candidate edits of widely varying evaluation durations, \sysname{} couples concurrent domain specialists with a duration-aware verification task scheduler (\cref{fig:sjf}).

\textbf{Concurrent Domain Specialists Over a Shared Cluster.}
Rather than prompting one generalist agent across an entire serving repository, \sysname{} runs parallel specialist streams covering operator kernels, execution graphs and speculative decoding, and scheduling or collective communication, coordinated by a global topology planner (\cref{fig:sjf}a). Each specialist receives asynchronous telemetry streams and immediately begins synthesizing its next hypothesis while peer patches evaluate on the shared cluster (\cref{fig:sjf}b).

\textbf{Duration-Aware Task Scheduling via SJF with Aging.}
Candidate patches incur markedly different GPU verification times depending on whether they adjust live scheduler parameters, rebind kernel graphs, or rebuild distributed process groups (\cref{fig:sjf}b, bottom). Under naive FIFO dispatch, a heavy topology reboot blocks rapid hot-update trials queued behind it. Our verification task scheduler implements a time-aware Shortest-Job-First (SJF) policy with linear aging: it estimates each candidate's verification duration from its AST modification scope, prioritizes fast Tier-1 ($\sim\!1$\,s) and Tier-2 ($\sim\!10$\,s) hot-evaluations ahead of heavy Tier-3 reboots ($\sim\!30$\,s)---for example, dispatching short \texttt{T1 \#4} ahead of queued \texttt{Tier-3 \#3} in \cref{fig:sjf}b---and ages waiting Tier-3 tasks linearly so macro topology transitions never starve.

\FloatBarrier
\subsection{RSI-Adapted Serving Engine: Multi-Tier Hot-Swap and Resident Cache}
\label{sec:design_hotswap}

\begin{figure}[!ht]
  \centering
  \includegraphics[width=\textwidth]{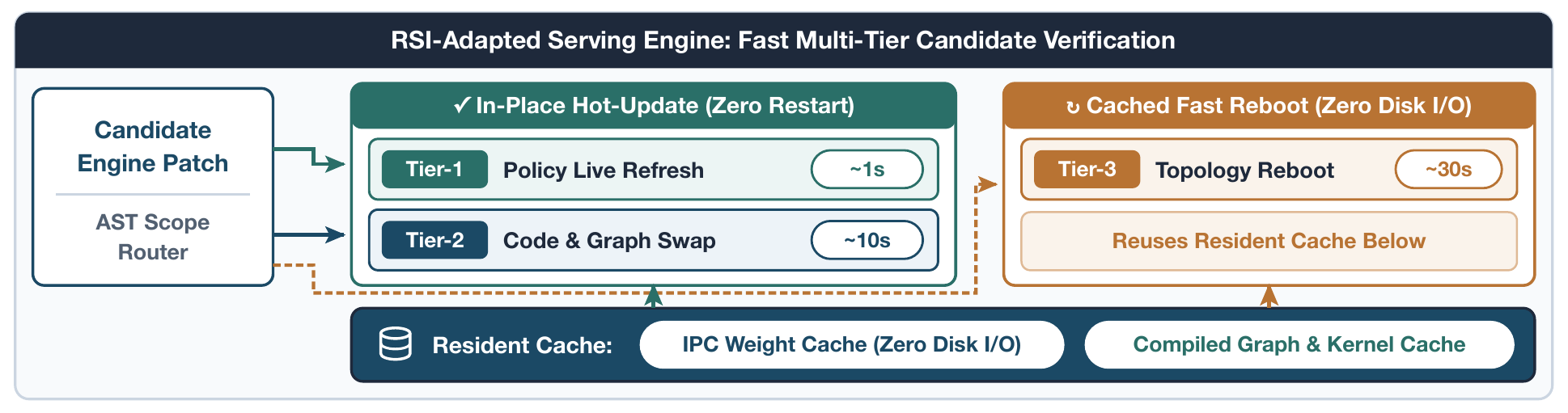}
  \caption{\textbf{RSI-adapted serving engine for fast multi-tier candidate verification.} Customized atop \texttt{SGLang}, \texttt{vLLM}, and \texttt{vLLM-Ascend}, an AST scope router dispatches scheduler edits to \textbf{Tier-1} live policy refresh ($\sim\!1$\,s), kernel/layer edits to \textbf{Tier-2} in-place code and graph swap ($\sim\!10$\,s), and topology edits to \textbf{Tier-3} cached fast reboot ($\sim\!30$\,s) backed by zero-disk-I/O IPC weights and compiled device graphs.}
  \label{fig:hotswap}
\end{figure}

Open-source serving engines are engineered for static long-lived deployments rather than rapid iterative self-modification: applying an agent's code patch naively requires tearing down distributed workers and reloading multi-hundred-gigabyte checkpoints from disk. Because serving optimizations never alter pretrained model weights, we perform targeted secondary development atop public base engines (\texttt{SGLang}, \texttt{vLLM}, and \texttt{vLLM-Ascend}) to build an \emph{RSI-adapted serving engine} (\cref{fig:hotswap}) that accelerates candidate verification across three execution tiers backed by a persistent resident cache.

\textbf{Engine Customization and Three-Tier Verification Routing (\cref{fig:hotswap}).}
We instrument distributed worker processes in \texttt{SGLang} (via ZMQ control hooks) and \texttt{vLLM}/\texttt{vLLM-Ascend} (via collective worker RPC extensions) with dynamic AST symbol rebinding, selective graph recapture, and C-speed invocation counters. An automated AST scope router maps each validated patch to the lightest safe verification tier:
\begin{enumerate}[leftmargin=1.6em, itemsep=2pt, topsep=2pt]
  \item \textbf{Tier-1 Policy Live Refresh ($\sim\!1$\,s, Zero Restart):} Runtime scheduling knobs---batch token budgets, prefill chunks, admission thresholds, and routing policies---sit outside captured device graphs and update live in worker memory.
  \item \textbf{Tier-2 Code \& Graph Swap ($\sim\!10$\,s, Zero Restart):} Operator kernels, attention backends, speculative verification logic, and model-layer methods broadcast across distributed ranks, atomically rebind target symbols in place, and selectively recapture affected device graphs while preserving resident weights and KV pools.
  \item \textbf{Tier-3 Cached Topology Reboot ($\sim\!30$\,s, Zero Disk I/O):} Only structural changes that reshape distributed process groups ($\text{TP}/\text{DP}/\text{EP}$), memory partitions, or draft-model mounting---or clean recovery from a faulty kernel exception---trigger a worker reboot.
\end{enumerate}

\textbf{Persistent Resident Weight and Compiled-Graph Cache.}
To make even Tier-3 restarts fast, a lightweight resident cache daemon pins model weight tensors in shared memory via zero-copy inter-process handles alongside compiled device graphs and kernel binaries (\cref{fig:hotswap}, bottom). Rebooting workers reattach to resident weights in under a second without disk I/O, while runtime invocation counters abort uninvoked dead-branch edits immediately after the golden fidelity probe.

\FloatBarrier
\section{Experimental Evaluation}
\label{sec:eval}

We evaluate our dual-evolving multi-agent workflow architecture and the \sysname{} runtime across production GPU and NPU clusters to answer four questions:
(1) How effectively does dual-loop evolution of active agent selection, per-agent workflows, and scoped memory improve speedup, token cost, and convergence time?
(2) How does \sysname{} compare against unconstrained \emph{Direct-Goal} agents and \emph{Sequential} loops across heterogeneous online serving clusters?
(3) How much waiting-bubble overhead and per-trial verification latency do parallel SJF dispatch, three-tier hot-swapping, and resident caching eliminate?
(4) What optimization ceilings does \sysname{} unlock over multi-hundred-round monotonic runs across contrasting hardware architectures?

\subsection{Experimental Setup and Controlled Protocol}
\label{sec:eval_setup}

\textbf{Heterogeneous Clusters, Models, and Base Serving Engines.}
\cref{tab:testbed} summarizes our evaluation clusters spanning NVIDIA Hopper (\texttt{H800} and \texttt{H20}), \rev{high-memory GPU nodes (\texttt{GPU-HM})}, and Huawei Ascend NPUs (\texttt{Ascend 910C} and multi-node \texttt{Ascend 950DT}). Across these platforms, we evaluate four frontier model families---hybrid Gated DeltaNet (\texttt{GDN}) linear-attention MoE (\texttt{Qwen-27B}, \texttt{Qwen-Next}, \texttt{Qwen-Flash}), multimodal vision-language (\texttt{Qwen-VL}), large-scale sparse MoE with Manifold-Constrained Hyper-Connections (\texttt{mHC}) (\texttt{DS-V4.1}, 685B), and compact sparse MoE (\texttt{Hy4-Flash}) models---with \sysname{}'s RSI-adapted engine customized atop three open-source base engines (\texttt{SGLang}~\cite{zheng2024sglang}, \texttt{vLLM}~\cite{kwon2023vllm}, and \texttt{vLLM-Ascend}). \rev{To reflect realistic production precision regimes, GPU clusters serve \texttt{FP8} checkpoints, while Ascend NPU deployments run \texttt{W4A8}/\texttt{W8A8} mixed-precision weights with \texttt{BF16} attention and language-modeling heads.}

\textbf{Baselines and Metrics.}
Within all controlled comparisons, every agentic arm is driven autonomously by the identical frozen \texttt{DeepSeek} inner solver starting from the exact same unmodified out-of-the-box engine baseline ($1.00\times$). To prevent cross-method information or runtime leakage, baseline arms do not access \sysname{}'s three-tier hot-swap hooks or resident IPC weight caches: we compare \textbf{\sysname{}} against (1) \textbf{\emph{Direct-Goal}}, an unassisted free-action coding agent interacting solely with raw source files and black-box cold-restart evaluations without diagnostic waterfalls or parameter schemas; and (2) \textbf{\emph{Sequential}}, a single-agent structured optimization loop running cold-restart evaluations under the same end-to-end fidelity gate (on deployments where dedicated senior-engineer manual tuning exists, we additionally mark the \textbf{\emph{Human Expert}} reference in trajectory plots). Reported speedups reflect verified lossless throughput, \textbf{Latency (s)} measures median (P50) end-to-end request latency, \textbf{Dev.\ Busy} measures active accelerator evaluation duty cycle, and \textbf{E2E Fidelity ($\overline{\Delta p}$)} measures end-to-end output token probability divergence across complete engine responses against the unmodified golden reference.

\begin{table}[H]
  \centering
  \caption{\textbf{Summary of heterogeneous GPU and NPU evaluation clusters.}}
  \label{tab:testbed}
  \small
  \setlength{\tabcolsep}{6.0pt}
  \resizebox{\textwidth}{!}{%
  \begin{tabular}{@{}llllll@{}}
    \toprule
    \textbf{Cluster} & \textbf{Accelerator} & \textbf{Memory / Dev.} & \textbf{Interconnect} & \textbf{Base-Engine} & \textbf{Models Evaluated} \\
    \midrule
    \rev{GPU-HM} & \rev{$8\times$ High-Memory GPU} & \rev{High-Cap.\ HBM} & \rev{High-BW Fabric} & \texttt{SGLang} & \texttt{DS-V4.1} (685B), \texttt{Qwen-Next} \\
    Hopper-H800 & $8\times$ NVIDIA H800 & $80$\,GB HBM3 & NVSwitch & \texttt{SGLang}, \texttt{vLLM} & \texttt{Qwen-27B}, \texttt{Qwen-Next}, \texttt{Qwen-Flash} \\
    Ascend-910C & $16\times$ Ascend 910C & $64$\,GB HBM & HCCS Mesh & \texttt{vLLM-Ascend} & \texttt{DS-V4.1} (685B) \\
    Ascend-950DT & $16\times$ Ascend 950DT & $96$\,GB HBM & 4-Node HCCS & \texttt{vLLM-Ascend} & \texttt{Qwen-VL} \\
    Hopper-H20-8x & $8\times$ NVIDIA H20 & $141$\,GB HBM3e & NVSwitch & \texttt{SGLang} & \texttt{DS-V4.1} (685B) \\
    Hopper-H20-4x & $4\times$ NVIDIA H20 & $141$\,GB HBM3e & NVSwitch & \texttt{SGLang} & \texttt{Hy4-Flash} \\
    \bottomrule
  \end{tabular}%
  }
\end{table}

\subsection{Workflow Self-Evolution: Outer Meta-Evolution, Scoped Memory, and Inner Adaptation}
\label{sec:eval_workflow}

\begin{figure}[!ht]
  \centering
  \includegraphics[width=\textwidth]{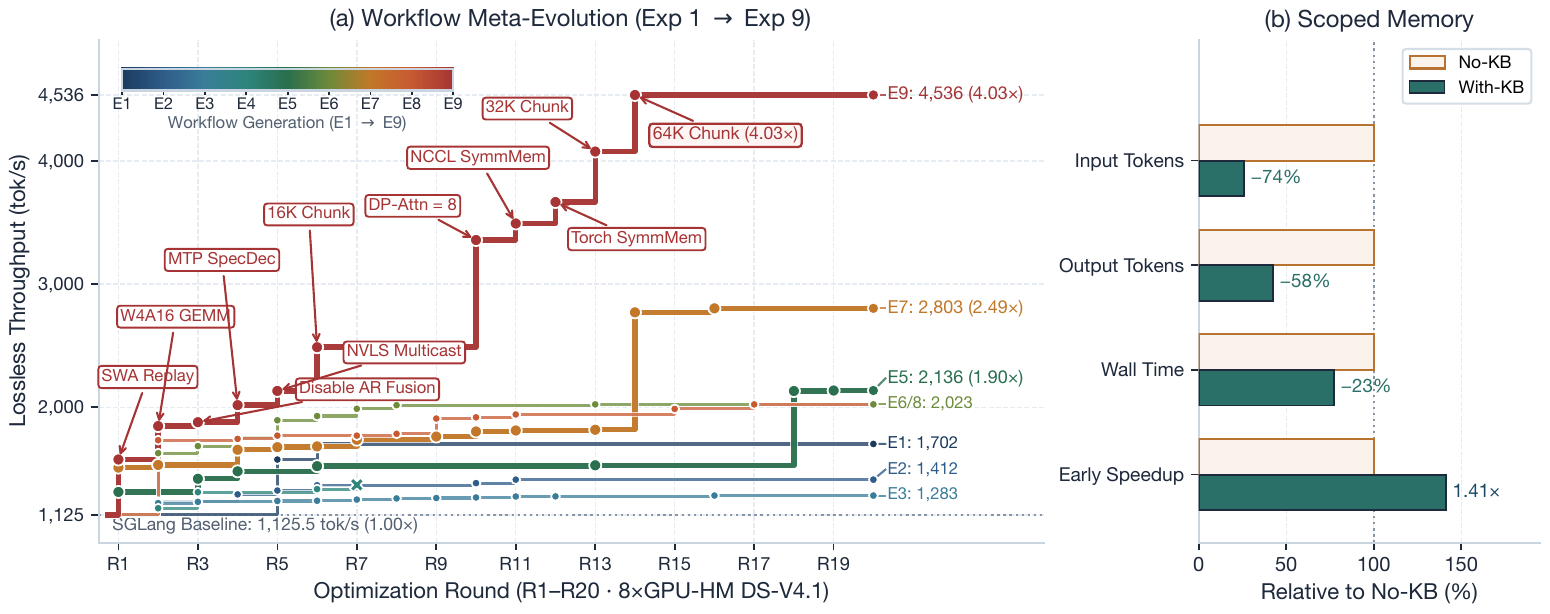}
  \caption{\textbf{Outer-loop workflow meta-evolution (\texttt{Exp 1} $\rightarrow$ \texttt{Exp 9}) and scoped experience memory.} \textbf{(a)} Twenty-round trajectories from an identical frozen \rev{$8\times$ GPU-HM} \texttt{DS-V4.1} baseline with zero cross-run hint leakage, annotating all accepted commits on \texttt{E9}. \textbf{(b)} Controlled Markdown experience memory ablation (\emph{With-KB} vs.\ \emph{No-KB}) on \rev{$8\times$ GPU-HM} \texttt{Qwen-Next}.}
  \label{fig:workflow_learning}
\end{figure}

\begin{figure}[!ht]
  \centering
  \includegraphics[width=\textwidth]{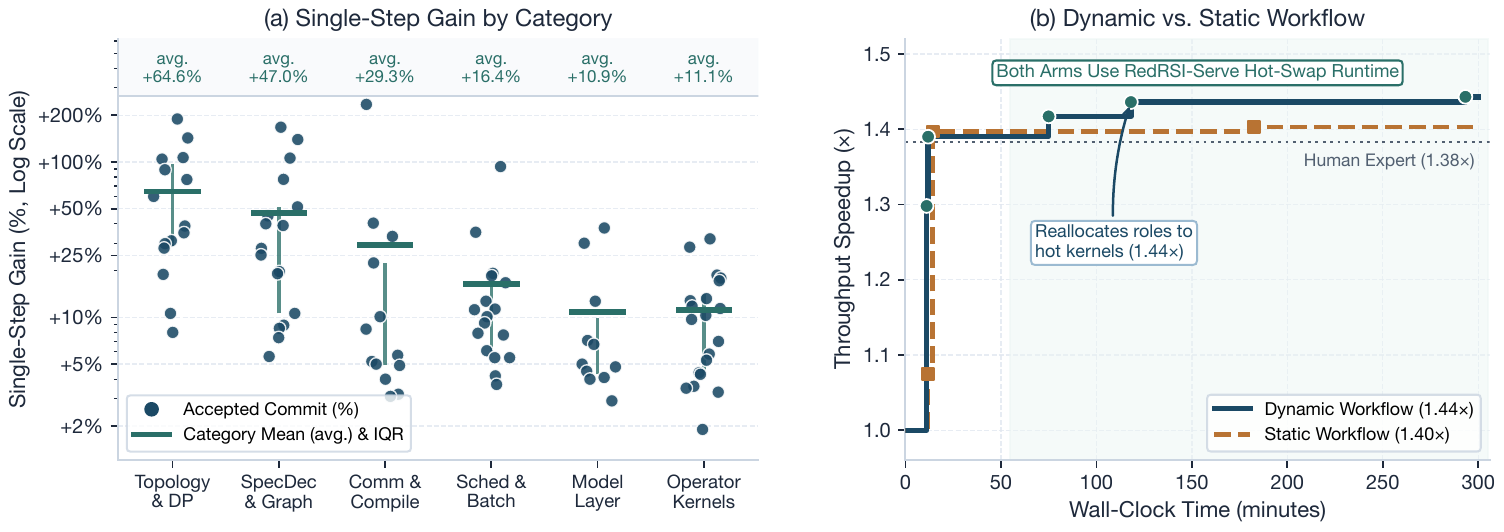}
  \caption{\textbf{Category speedup spectrum and controlled dynamic vs.\ static multi-agent ablation.} \textbf{(a)} Log-scaled single-step percentage throughput gains across six engine domains, with horizontally aligned category means (\texttt{avg.}) reported at the top. \textbf{(b)} Controlled ablation on $8\times$ H800 (\texttt{Qwen-Next}) where \emph{both} Dynamic and Static workflows run atop the full \sysname{} parallel SJF and hot-swap runtime.}
  \label{fig:evolution_results}
\end{figure}

We first isolate the impact of outer-loop workflow meta-evolution and scoped experience memory (\cref{fig:workflow_learning}), followed by inner-loop online agent selection and adaptation (\cref{fig:evolution_results}).

\textbf{Pareto Gains from Trajectory-Audited Meta-Evolution and Scoped Memory (\cref{fig:workflow_learning}).}
Auditing execution trajectories across \texttt{Exp 1}--\texttt{Exp 9} (\cref{fig:workflow_learning}a; ledger in \cref{app:workflow_evolution}) reveals why evolving per-agent workflows is essential even with a frozen solver LLM. Early workflow versions plateau prematurely when shallow code digests hide factory-registered operator backends, when unguided search oscillates across micro-tweaks, or when omitting causal post-mortem auditing (\texttt{E3}) blinds subsequent rounds to why prior trials failed. Enforcing monotonic branch rollback across outer-loop audits promotes full-branch AST quantization indexing, cross-rank load-spread metrics, and coarse-to-fine ordering---enabling agents to unlock data-parallel attention and symmetric-memory collectives before scaling large prefill chunks, while reducing prompt token overhead. Complementing workflow evolution, distilling atomic, prerequisite-tagged Markdown rules (\emph{With-KB}, \cref{fig:workflow_learning}b) eliminates redundant trial-and-error probing, substantially cutting both token consumption and wall-clock time while preserving hardware-specific roofline isolation (\cref{app:workflow_evolution}).

\textbf{Cross-Layer Gain Spectrum and Dynamic vs.\ Static Agent-Pool Ablation (\cref{fig:evolution_results}).}
\cref{fig:evolution_results}a shows that macro topology and speculative-graph transitions provide the largest average step-function leaps, whereas operator-kernel, scheduler, collective, and model-layer patches contribute recurring medium-scale gains that compound multiplicatively once structural bottlenecks clear. To verify that inner-loop agent adaptation matters independently of runtime execution speed, \cref{fig:evolution_results}b runs both a fixed-role \emph{Static Workflow} and our \emph{Dynamic Workflow} on the exact same \sysname{} hot-swap runtime with identical $M=4$ concurrency. Both arms rapidly capture early parallel gains at identical velocity; once initial MoE paths saturate, however, the static pool wastes budget querying dead or exhausted branches, whereas dynamic pruning and agent spawning reallocate capacity to hot indexing and graph-capture paths to reach a higher lossless frontier.

\subsection{Online Serving Performance and Co-Designed Runtime Efficiency}
\label{sec:eval_online}

\begin{figure}[!ht]
  \centering
  \includegraphics[width=\textwidth]{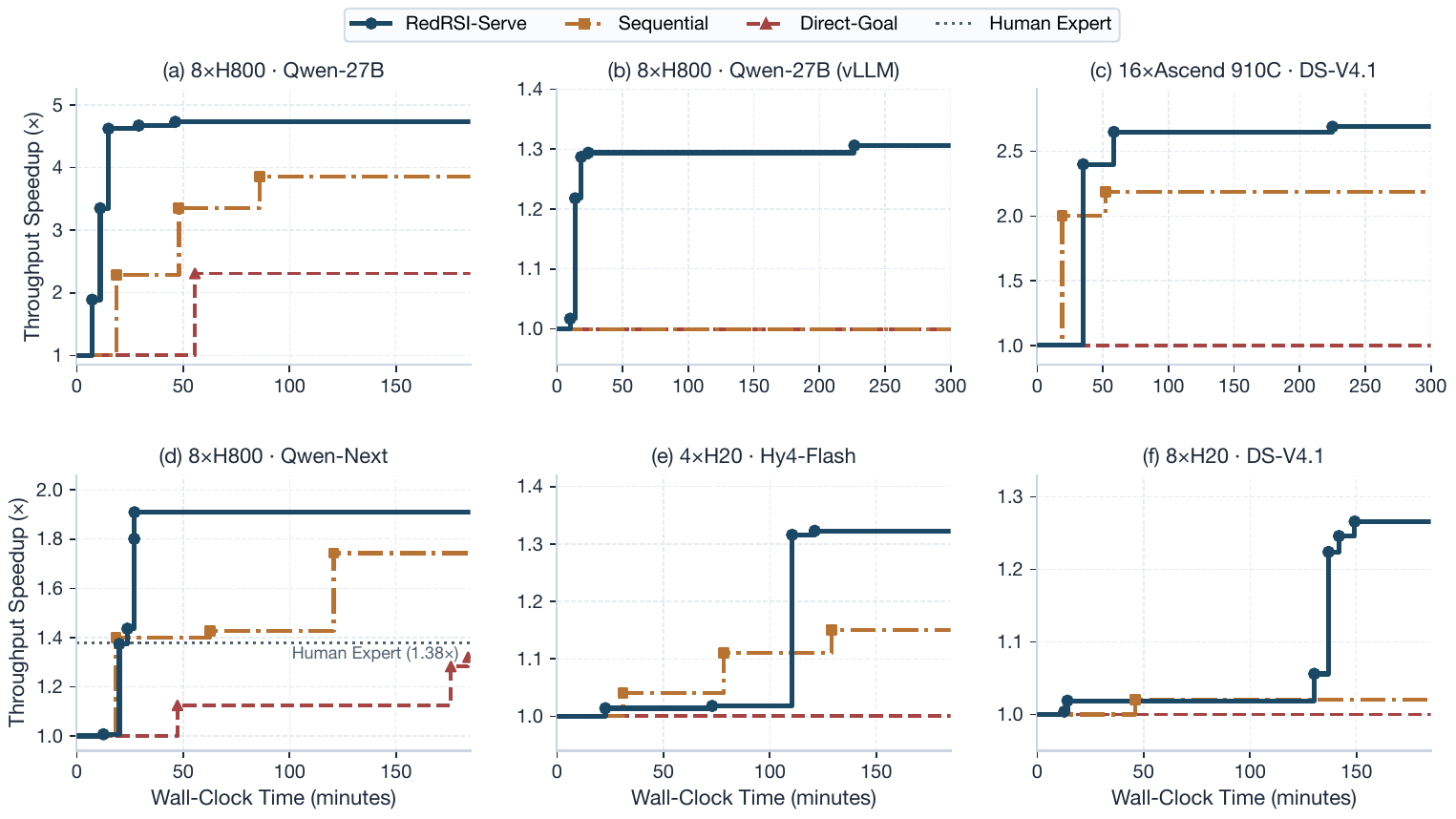}
  \caption{\textbf{Controlled convergence trajectories across six heterogeneous online serving scenarios \rev{under matched wall-clock budgets ($3$\,h--$5$\,h)}.} Starting from identical out-of-the-box engine baselines ($1.00\times$), \sysname{} consistently converges faster and reaches substantially higher lossless frontiers than \emph{Sequential} and \emph{Direct-Goal} across all six GPU and NPU scenarios.}
  \label{fig:convergence}
\end{figure}

\begin{figure}[!ht]
  \centering
  \includegraphics[width=\textwidth]{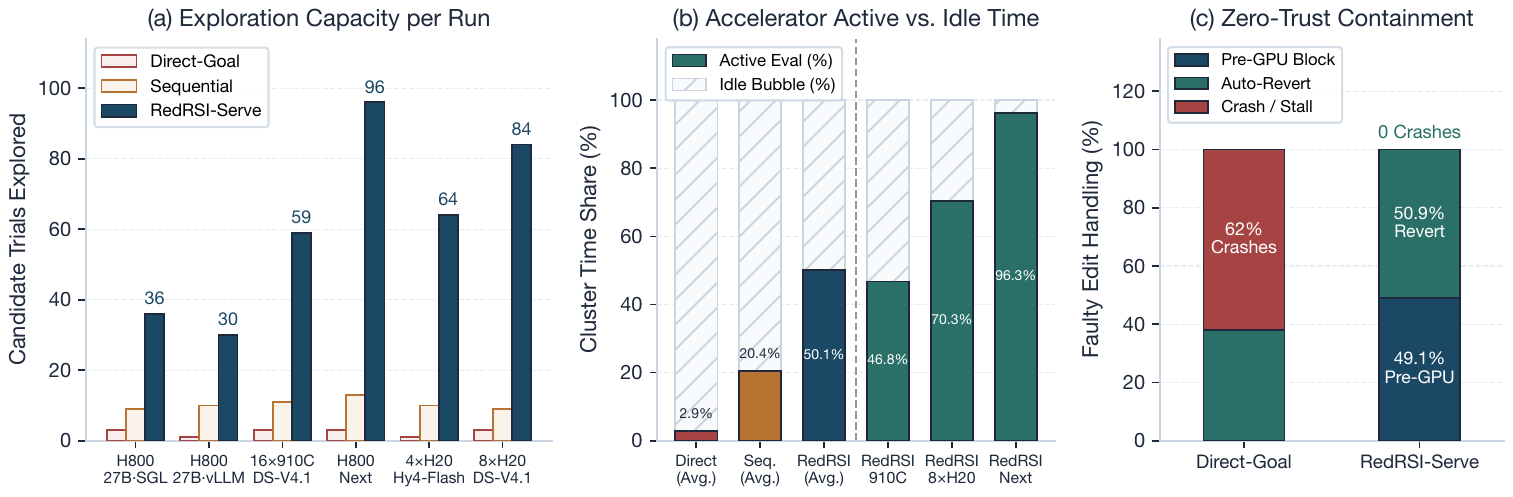}
  \caption{\textbf{Exploration capacity, accelerator utilization, and zero-trust containment \rev{across the six controlled scenarios in \cref{tab:online_results}}.} \textbf{(a)} Candidate trials explored per run. \textbf{(b)} Active accelerator evaluation share vs.\ idle bubbles (six-scenario averages alongside representative clusters). \textbf{(c)} Out-of-bounds and faulty edit containment.}
  \label{fig:ttt}
\end{figure}

\begin{figure}[!ht]
  \centering
  \includegraphics[width=\textwidth]{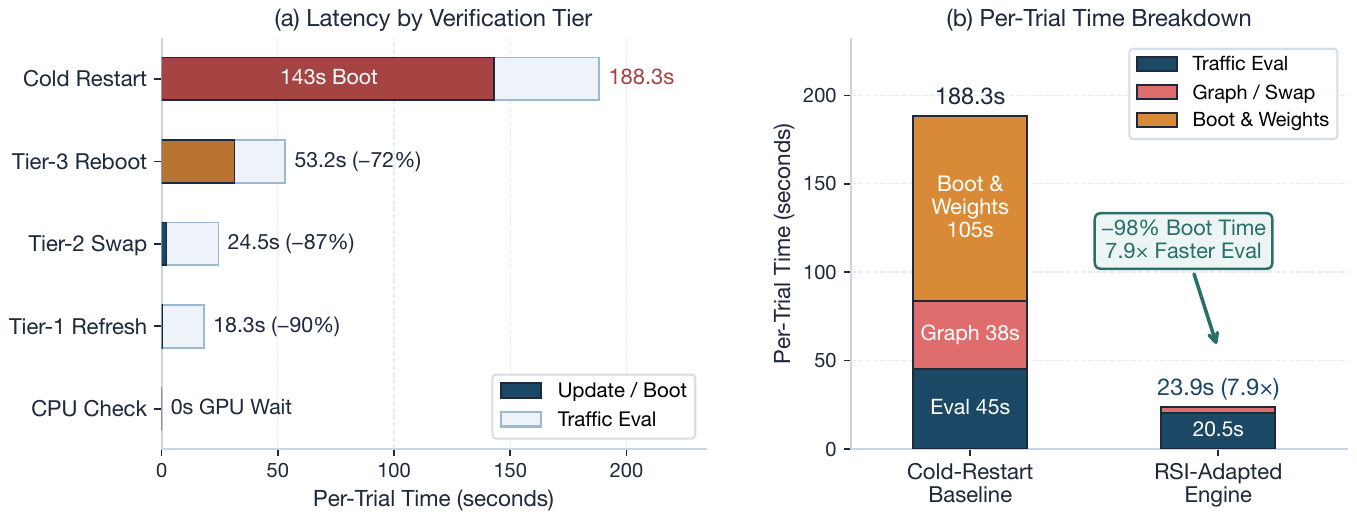}
  \caption{\textbf{Verification latency hierarchy and per-trial wall-clock time breakdown.} \textbf{(a)} Separating update/boot overhead from traffic evaluation confirms strict latency ordering: CPU Check $<$ Tier-1 $<$ Tier-2 $<$ Tier-3 $\ll$ Cold Restart. \textbf{(b)} Per-trial wall-clock time breakdown contrasting a cold-restart baseline against \sysname{}'s RSI-adapted serving engine.}
  \label{fig:microbench}
\end{figure}

We next evaluate end-to-end online serving performance (\cref{tab:online_results} and \cref{fig:convergence}) and dissect runtime exploration capacity, safety containment, and per-trial time breakdown (\cref{fig:ttt,fig:microbench}).

\begin{table}[!htbp]
  \centering
  \caption{\textbf{Controlled online serving comparison across \emph{Direct-Goal}, \emph{Sequential}, and \sysname{} \rev{within an identical wall-clock budget per scenario (up to $5$\,h, matched across all three methods; trajectories in \cref{fig:convergence})}, starting from identical out-of-the-box engine baselines ($1.00\times$).}}
  \label{tab:online_results}
  \small
  \setlength{\tabcolsep}{5.6pt}
  \resizebox{\textwidth}{!}{%
  \begin{tabular}{@{}llcccccc@{}}
    \toprule
    \textbf{Cluster \& Model \& Base-Engine} & \textbf{Method} & \textbf{Base} & \textbf{Optimized (tok/s)} & \textbf{Speedup} & \textbf{Latency (s)} & \textbf{Trials} & \textbf{Dev.\ Busy} \\
    \midrule
    \multirow{3}{*}{\begin{tabular}{@{}l@{}}$8\times$ H800 (\texttt{Qwen-27B})\\ \texttt{SGLang} (v0.5.22)\end{tabular}}
      & Direct-Goal & $1083.4$ & $2501.0$ & $2.31\times$ & $19.65$ & $3$ & $4.6\%$ \\
      & Sequential & $1078.1$ & $4150.7$ & $3.85\times$ & $11.45$ & $9$ & $24.8\%$ \\
      & \cellcolor{SoftBlue}\textbf{\sysname{}} & \cellcolor{SoftBlue}$1069.6$ & \cellcolor{SoftBlue}$\mathbf{5059.3}$ & \cellcolor{SoftBlue}$\mathbf{4.73\times}$ & \cellcolor{SoftBlue}$\mathbf{4.86}$ & \cellcolor{SoftBlue}$\mathbf{36}$ & \cellcolor{SoftBlue}$\mathbf{38.8\%}$ \\
    \midrule
    \multirow{3}{*}{\begin{tabular}{@{}l@{}}$8\times$ H800 (\texttt{Qwen-27B})\\ \texttt{vLLM} (v0.34.0)\end{tabular}}
      & Direct-Goal & $1002.9$ & $1002.9$ & $1.00\times$ & $11.35$ & $1$ & $0.0\%$ \\
      & Sequential & $1003.0$ & $1003.0$ & $1.00\times$ & $11.33$ & $10$ & $4.4\%$ \\
      & \cellcolor{SoftBlue}\textbf{\sysname{}} & \cellcolor{SoftBlue}$991.1$ & \cellcolor{SoftBlue}$\mathbf{1294.7}$ & \cellcolor{SoftBlue}$\mathbf{1.31\times}$ & \cellcolor{SoftBlue}$\mathbf{8.04}$ & \cellcolor{SoftBlue}$\mathbf{30}$ & \cellcolor{SoftBlue}$\mathbf{17.1\%}$ \\
    \midrule
    \multirow{3}{*}{\begin{tabular}{@{}l@{}}$16\times$ Ascend 910C (\texttt{DS-V4.1})\\ \texttt{vLLM-Ascend} (v0.32.0rc1)\end{tabular}}
      & Direct-Goal & $78.9$ & $78.9$ & $1.00\times$ & $49.80$ & $3$ & $2.1\%$ \\
      & Sequential & $76.9$ & $168.2$ & $2.19\times$ & $27.30$ & $11$ & $17.1\%$ \\
      & \cellcolor{SoftBlue}\textbf{\sysname{}} & \cellcolor{SoftBlue}$85.1$ & \cellcolor{SoftBlue}$\mathbf{228.8}$ & \cellcolor{SoftBlue}$\mathbf{2.69\times}$ & \cellcolor{SoftBlue}$\mathbf{27.08}$ & \cellcolor{SoftBlue}$\mathbf{59}$ & \cellcolor{SoftBlue}$\mathbf{46.8\%}$ \\
    \midrule
    \multirow{3}{*}{\begin{tabular}{@{}l@{}}$8\times$ H800 (\texttt{Qwen-Next})\\ \texttt{SGLang} (v0.5.22)\end{tabular}}
      & Direct-Goal & $1454.1$ & $1919.1$ & $1.32\times$ & $4.27$ & $3$ & $6.0\%$ \\
      & Sequential & $1444.0$ & $2516.2$ & $1.74\times$ & $2.97$ & $13$ & $31.7\%$ \\
      & \cellcolor{SoftBlue}\textbf{\sysname{}} & \cellcolor{SoftBlue}$1436.6$ & \cellcolor{SoftBlue}$\mathbf{2742.9}$ & \cellcolor{SoftBlue}$\mathbf{1.91\times}$ & \cellcolor{SoftBlue}$\mathbf{2.84}$ & \cellcolor{SoftBlue}$\mathbf{96}$ & \cellcolor{SoftBlue}$\mathbf{96.3\%}$ \\
    \midrule
    \multirow{3}{*}{\begin{tabular}{@{}l@{}}$4\times$ H20 (\texttt{Hy4-Flash})\\ \texttt{SGLang} (v0.5.22)\end{tabular}}
      & Direct-Goal & $718.1$ & $718.1$ & $1.00\times$ & $16.92$ & $1$ & $0.0\%$ \\
      & Sequential & $718.1$ & $826.0$ & $1.15\times$ & $13.45$ & $10$ & $21.4\%$ \\
      & \cellcolor{SoftBlue}\textbf{\sysname{}} & \cellcolor{SoftBlue}$717.8$ & \cellcolor{SoftBlue}$\mathbf{949.2}$ & \cellcolor{SoftBlue}$\mathbf{1.32\times}$ & \cellcolor{SoftBlue}$\mathbf{11.52}$ & \cellcolor{SoftBlue}$\mathbf{64}$ & \cellcolor{SoftBlue}$\mathbf{31.5\%}$ \\
    \midrule
    \multirow{3}{*}{\begin{tabular}{@{}l@{}}$8\times$ H20 (\texttt{DS-V4.1})\\ \texttt{SGLang} (v0.5.22)\end{tabular}}
      & Direct-Goal & $710.6$ & $710.6$ & $1.00\times$ & $16.40$ & $3$ & $4.8\%$ \\
      & Sequential & $710.6$ & $724.3$ & $1.02\times$ & $15.88$ & $9$ & $22.8\%$ \\
      & \cellcolor{SoftBlue}\textbf{\sysname{}} & \cellcolor{SoftBlue}$709.5$ & \cellcolor{SoftBlue}$\mathbf{898.6}$ & \cellcolor{SoftBlue}$\mathbf{1.27\times}$ & \cellcolor{SoftBlue}$\mathbf{11.62}$ & \cellcolor{SoftBlue}$\mathbf{84}$ & \cellcolor{SoftBlue}$\mathbf{70.3\%}$ \\
    \bottomrule
  \end{tabular}%
  }
\end{table}

\textbf{Why \sysname{} Outperforms \emph{Direct-Goal} and \emph{Sequential} Baselines (\cref{tab:online_results} and \cref{fig:convergence}).}
Across all evaluated clusters, three structural behaviors separate \sysname{} from prior agentic baselines. First, unconstrained \emph{Direct-Goal} agents spend most of their wall-clock budget scanning sprawling engine codebases and recovering from unguarded distributed restarts---stalling completely on distributed NPU and \texttt{vLLM} deployments while remaining flat for $75$--$110$\,minutes before discovering late flag edits on single-node GPUs. Second, \emph{Sequential} loops preserve numerical safety and capture initial graph-capture or batching gains, but serialize single-agent CPU synthesis with engine restarts; on compute-bound Hopper \texttt{H20} deployments (\cref{fig:convergence}e,f), sequential search exhausts its budget after basic decode-graph flags without reaching source-level kernel or speculative-verification synergy. Third, by combining high-density hot-swap exploration with coordinated multi-agent search across topology, scheduling, and kernels, \sysname{} unlocks compound optimizations---such as data-parallel attention paired with multi-step speculative verification graphs and custom sparse-attention indexers---simultaneously elevating throughput and cutting request latency.

\textbf{Runtime Efficiency, Per-Trial Time Reduction, and Zero-Crash Containment (\cref{fig:ttt,fig:microbench}).}
Decoupling concurrent CPU synthesis from hardware dispatch via SJF queuing multiplies hypothesis throughput across all six clusters (\cref{fig:ttt}a) while more than doubling active accelerator duty cycle relative to sequential loops (\cref{fig:ttt}b). At the trust boundary, pre-GPU sandbox checks filter roughly half of invalid or out-of-bounds edits at zero cluster cost, while transactional rollback contains every remaining kernel fault or fidelity drift with zero unhandled crashes (\cref{fig:ttt}c). On the engine side, maintaining a strict three-tier verification hierarchy (\cref{fig:microbench}a) collapses average per-trial startup and graph-warmup overhead by nearly two orders of magnitude (\cref{fig:microbench}b), eliminating disk checkpoint reloads and early-aborting dead-branch trials to compress end-to-end trial wall-clock time by nearly $8\times$.

\subsection{Generalization to High-Concurrency Batch Throughput Workloads}
\label{sec:eval_offline}

Applying the identical multi-agent architecture and \sysname{} runtime to high-concurrency batch workloads across all six evaluation clusters from \cref{tab:testbed} (\cref{tab:offline_results}) confirms automatic regime adaptation without manual retuning. Driven by live profiler telemetry, specialist agents pivot away from small-batch latency replay toward KV-memory wave consolidation, symmetric-memory collectives, and fused sparse-attention or NPU normalization kernels---\rev{achieving strict byte-exact end-to-end output parity ($\overline{\Delta p}=0.0000$) on the final promoted engine across all four GPU clusters and $16\times$ Ascend 950DT (with all intermediate NPU kernel commits bounded within $\overline{\Delta p}\le 0.0057$), alongside calibrated lossless reduction fidelity ($\overline{\Delta p}=0.0149$) on $16\times$ Ascend 910C}.

\begin{table}[!ht]
  \centering
  \caption{\textbf{Cross-architecture generalization and end-to-end lossless fidelity across all six clusters from \cref{tab:testbed} under high-concurrency batch workloads.} \rev{$\overline{\Delta p}=0.0000$ denotes strict byte-exact output parity on the promoted engine; \emph{Pass} denotes teacher-forced divergence within the calibrated hardware noise floor.}}
  \label{tab:offline_results}
  \small
  \setlength{\tabcolsep}{6.0pt}
  \resizebox{\textwidth}{!}{%
  \begin{tabular}{@{}llllcccc@{}}
    \toprule
    \textbf{Cluster} & \textbf{Model} & \textbf{Base-Engine} & \textbf{Base} & \textbf{Optimized (tok/s)} & \textbf{Speedup} & \textbf{Dev.\ Busy} & \textbf{E2E Fidelity ($\overline{\Delta p}$)} \\
    \midrule
    $16\times$ Ascend 910C & \texttt{DS-V4.1} & \texttt{vLLM-Ascend} & $96.3$ & $\mathbf{429.7}$ & $\mathbf{4.46\times}$ & $45.0\%$ & $0.0149$ (Pass) \\
    \rev{$8\times$ GPU-HM} & \texttt{DS-V4.1} & \texttt{SGLang} & $1125.9$ & $\mathbf{4605.9}$ & $\mathbf{4.10\times}$ & $68.4\%$ & $\mathbf{0.0000}$ \\
    $8\times$ NVIDIA H20 & \texttt{DS-V4.1} & \texttt{SGLang} & $504.3$ & $\mathbf{1026.1}$ & $\mathbf{2.03\times}$ & $61.2\%$ & $\mathbf{0.0000}$ \\
    $8\times$ NVIDIA H800 & \texttt{Qwen-Next} & \texttt{SGLang} & $1245.0$ & $\mathbf{2229.6}$ & $\mathbf{1.79\times}$ & $49.0\%$ & $\mathbf{0.0000}$ \\
    \rev{$16\times$ Ascend 950DT} & \rev{\texttt{Qwen-VL}} & \rev{\texttt{vLLM-Ascend}} & \rev{$1612.1$} & \rev{$\mathbf{2353.4}$} & \rev{$\mathbf{1.46\times}$} & \rev{$62.9\%$} & \rev{$\mathbf{0.0000}$} \\
    $4\times$ NVIDIA H20 & \texttt{Hy4-Flash} & \texttt{SGLang} & $594.9$ & $\mathbf{854.4}$ & $\mathbf{1.44\times}$ & $37.2\%$ & $\mathbf{0.0000}$ \\
    \bottomrule
  \end{tabular}%
  }
\end{table}

\FloatBarrier
\subsection{Long-Horizon Full-Stack Optimization Trajectories}
\label{sec:eval_cases}

\begin{figure}[!ht]
  \centering
  \includegraphics[width=\textwidth]{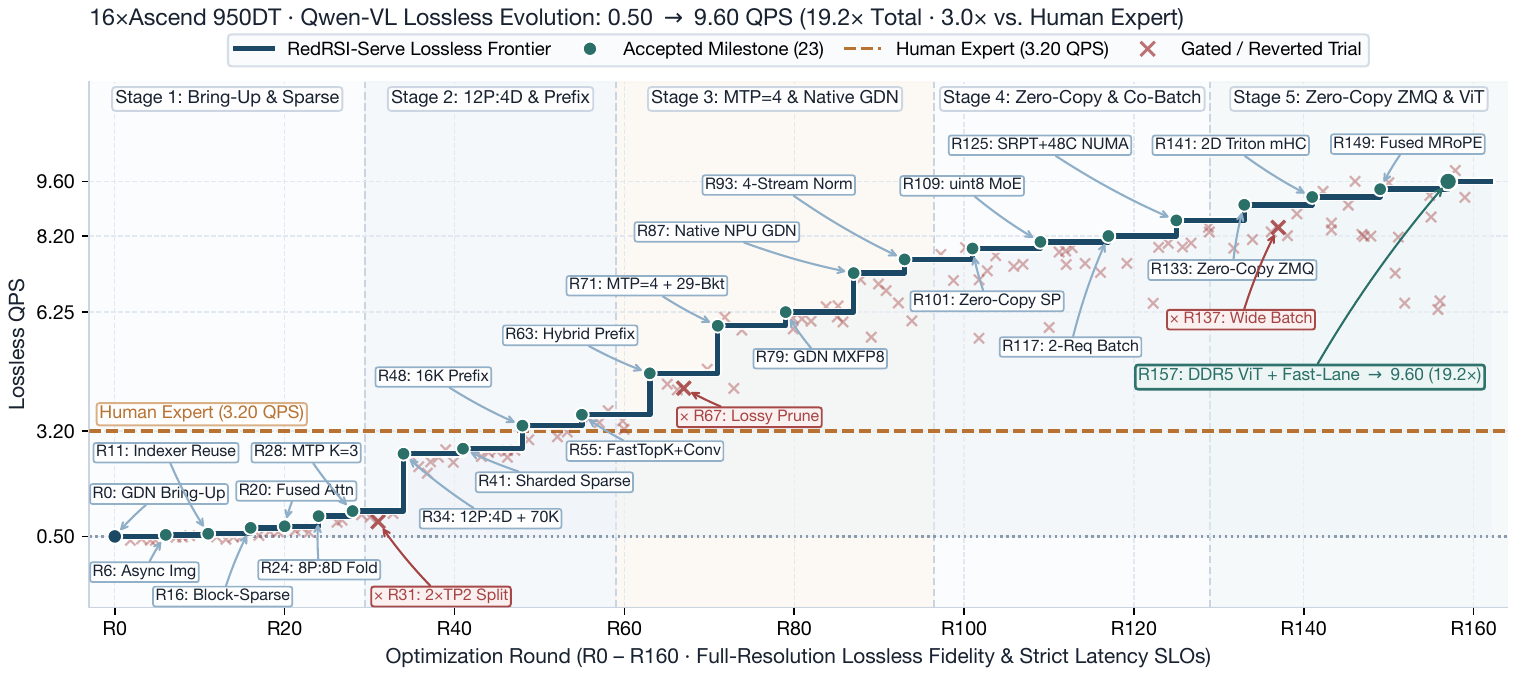}
  \caption{\textbf{End-to-end five-stage autonomous lossless optimization on $16\times$ Ascend 950DT (\texttt{Qwen-VL} multimodal agent serving: $0.50 \rightarrow 9.60$\,QPS, $19.2\times$ total / $3.0\times$ vs.\ Human Expert under all four strict latency SLOs).} Step heights reflect empirical per-commit speedup magnitudes across all $23$ accepted lossless milestones (itemized in \cref{tab:app_950dt_ledger}); markers ($\times$) denote no-gain or SLO/fidelity-gated trials automatically reverted by \sysname{}.}
  \label{fig:950dt_full_showcase}
\end{figure}

\begin{figure}[!ht]
  \centering
  \includegraphics[width=\textwidth]{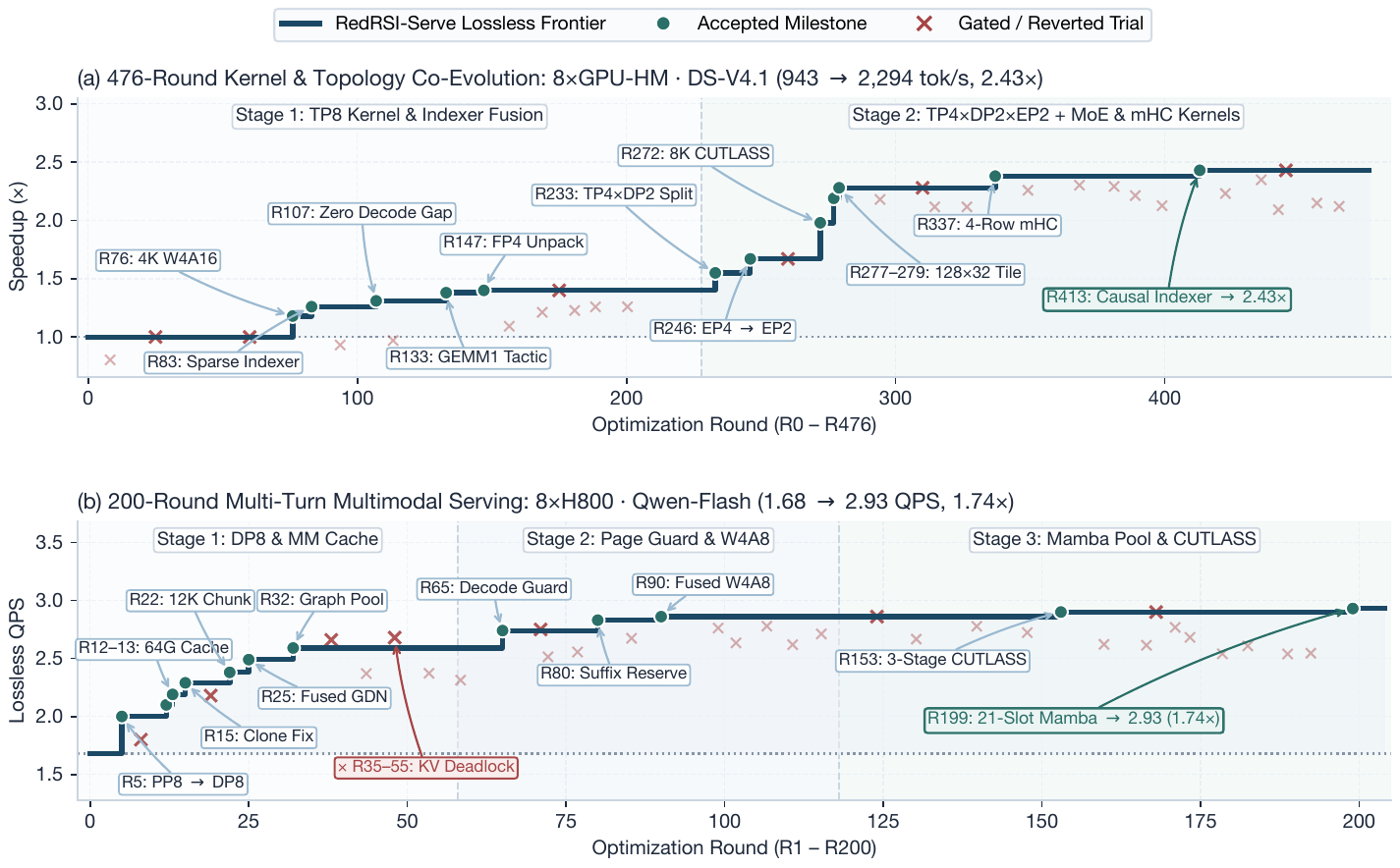}
  \caption{\textbf{Multi-hundred-round strictly monotonic optimization trajectories on GPU clusters with full milestone annotations.} \textbf{(a)} 476-round kernel and topology co-evolution on \rev{$8\times$ GPU-HM} \texttt{DS-V4.1}; \textbf{(b)} 200-round multi-turn multimodal agent serving on $8\times$ H800 \texttt{Qwen-Flash}.}
  \label{fig:long_horizon}
\end{figure}

To examine the long-horizon optimization ceiling of \sysname{} from initial bring-up to hardware saturation, \cref{fig:950dt_full_showcase} presents our five-stage autonomous lossless evolution on $16\times$ Ascend 950DT \rev{under long-context multimodal agent workloads ($\sim\!40$\,K average input tokens, full native vision resolution with zero token pruning, and lossless end-to-end task accuracy across $>2{,}000$ evaluation prompts}; full per-milestone ledger in \cref{app:950dt_ledger}, \cref{tab:app_950dt_ledger}), and \cref{fig:long_horizon} presents two multi-hundred-round trajectories on \rev{GPU clusters} (additional $100$--$282$ round trajectories and verbatim source patches appear in \cref{app:more_trajectories,app:patches}).

\textbf{Cross-Platform Long-Horizon Insights (\cref{fig:950dt_full_showcase,fig:long_horizon}).}
Inspecting these long-horizon trajectories highlights two fundamental properties of full-stack Infra RSI that isolated operator tuners cannot achieve. First, \emph{sustained breakthroughs rely on prerequisite-chained stage transitions}: across both Ascend NPUs (\cref{fig:950dt_full_showcase}) and \rev{GPU clusters} (\cref{fig:long_horizon}a), initial single-topology kernel and layout refinements eventually hit a hard roofline plateau. Only when the global coordinator restructures distributed parallelism---pivoting to asymmetric $12\text{P}:4\text{D}$ prefill--decode disaggregation on $16\times$ Ascend 950DT or multi-replica $\text{TP}\times\text{DP}\times\text{EP}$ sharding on \rev{$8\times$ GPU-HM}---do tensor shapes and HBM headroom shift enough to unlock subsequent waves of custom native kernels and static execution graphs. Even after kernel and single-request scheduling paths saturate on $16\times$ Ascend 950DT, cross-layer coordination opens a further frontier: eliminating sequence-parallel activation copies and multi-megabyte ZMQ multimodal IPC serialization unlocks lossless two-request prefill co-batching, which---combined with in-place 2D Triton hyper-connection kernels, fused gated norms, host DDR5 shared ViT embedding caching, and anti-interference deep-turn routing---carries qualified throughput to $3.0\times$ the human-expert baseline while satisfying all four tail-latency SLOs simultaneously.

Second, \emph{strict transactional gating is essential to sustain monotonic progress over hundreds of rounds}. Real cross-stack exploration inevitably encounters deceptive shortcuts---such as lossy token pruning, decode splits, or over-aggressive cold co-batch thresholds that breach tail E2E SLOs (\cref{fig:950dt_full_showcase}) and unreserved KV-cache allocations that deadlock multi-turn agent traffic (\cref{fig:long_horizon}b). Because \sysname{} intercepts and rolls back dozens of regressive or lossy proposals ($\times$) automatically while retaining causal post-mortems, autonomous runs sustain strictly non-decreasing frontiers across $160$ to $476$ consecutive rounds with zero accuracy loss and zero serving errors.

\FloatBarrier
\section{Related Work}
\label{sec:related}

\textbf{LLM Inference Serving Systems.}
Production LLM serving engines have advanced rapidly through paged KV-cache management in vLLM~\cite{kwon2023vllm}, RadixAttention prefix caching and structured execution in SGLang~\cite{zheng2024sglang}, chunked prefill scheduling in Sarathi-Serve~\cite{agrawal2024sarathi}, high-performance attention kernels in FlashInfer~\cite{ye2025flashinfer} and FlashAttention-3~\cite{shah2024flashattention3}, speculative tree decoding~\cite{li2024eagle2}, and prefill--decode disaggregation in DistServe~\cite{zhong2024distserve} and Mooncake~\cite{qin2025mooncake}. While these systems expose rich optimization mechanisms, their joint configuration and source-level extension surface varies sharply across GPUs, NPUs, and traffic distributions. \sysname{} complements existing engines by co-designing a trustworthy, hot-swappable RSI layer that automates cross-stack adaptation in place.

\textbf{Automated Operator Synthesis and Kernel Agents.}
Classical tensor compilers such as TVM/Ansor~\cite{zheng2020ansor} search tile schedules for static subgraphs, while recent LLM-driven agents target GPU and NPU kernel generation. Benchmarks such as KernelBench~\cite{ouyang2025kernelbench} and TritonBench~\cite{li2025tritonbench} evaluate standalone operator synthesis, and evolutionary coding systems including FunSearch~\cite{romera2024funsearch}, AlphaEvolve~\cite{novikov2025alphaevolve}, \emph{The AI CUDA Engineer}~\cite{lange2025aicuda}, CANNBot-CAKE~\cite{cannbot2026}, and batch-invariant kernel synthesis~\cite{batchinvariance2026} achieve strong speedups with sandboxed compilation and numerical verification on isolated kernels. However, standalone kernel gains often fail to translate into end-to-end serving throughput due to graph-capture breaks, scheduler contention, or collective bottlenecks. \sysname{} elevates autonomous optimization from isolated operators to live, full-stack serving engines.

\textbf{Infrastructure RSI and Self-Evolving Workflows.}
Benchmarks extending from SWE-bench~\cite{jimenez2024swebench} to infrastructure suites such as InfraBench~\cite{gao2026infrabench} and SWE-Serve~\cite{sweserve2026,deng2026infradev} underscore the operational fragility of autonomous systems engineering. For end-to-end infrastructure tuning, VibeServe~\cite{kamahori2026vibeserve} and SEIS~\cite{xu2026seis} pioneer agentic search over bespoke serving stacks, InfraRSI~\cite{tian2026infrarsi} optimizes distributed training under fixed contracts, and FleetRSI~\cite{liu2026fleetrsi} scales serving exploration via agent--GPU disaggregation. On the runtime side, RSInfer~\cite{wu2026rsinfer} mitigates restart latency via a clean-slate microkernel isolating persistent GPU state from reloadable logic; in contrast, \sysname{} enables non-intrusive three-tier hot-updates and resident weight/graph caches directly atop production base engines (SGLang, vLLM, and vLLM-Ascend). Meanwhile, workflow-evolution methods such as ADAS~\cite{hu2024adas}, AFlow~\cite{zhang2025aflow}, Darwin G\"odel Machine~\cite{zhang2025dgm}, and HarnessPro~\cite{pan2026harnesspro} adapt agent topologies offline, whereas \sysname{} couples dual-loop multi-agent workflow evolution and hardware-scoped memory with task-scheduled, hot-swappable serving clusters.

\section{Conclusion}
\label{sec:conclusion}

We presented a dual-evolving multi-agent Infra RSI workflow architecture together with \sysname{}, a co-designed serving optimization system for production LLM inference clusters. Without modifying foundation model weights, our architecture maintains concurrent domain-specialized agent streams whose active agent pool and per-agent workflows both adapt dynamically and meta-evolve across runs alongside hardware-scoped experience memory; underneath them, \sysname{} enforces strict engine-only sandboxing with overlapped CPU compilation and end-to-end lossless verification, eliminates agent--accelerator waiting bubbles via concurrent domain specialists and duration-aware verification task scheduling, and cuts per-trial verification latency by up to $90\%$ through an RSI-adapted serving engine backed by persistent IPC weight and compiled-graph caches. Across heterogeneous NVIDIA GPUs and Huawei Ascend NPUs, four frontier LLM families, and three open-source base engines, \sysname{} achieves $100\%$ crash-free completion with lossless accuracy, \rev{boosts active accelerator utilization by $1.5\times$--$3.9\times$ ($2.5\times$ on average)}, and delivers up to $4.73\times$ controlled online serving speedup, $4.46\times$ batch throughput speedup, and $19.2\times$ ($3.0\times$ human-expert throughput) end-to-end bring-up-to-production acceleration.

\FloatBarrier
\bibliographystyle{unsrtnat}
{\footnotesize\setstretch{1.04}
\setlength{\bibsep}{1.6pt plus 0.4pt}
\bibliography{references}

@article{tian2026infrarsi,
  title={{InfraRSI}: Harnessing Recursive Self-Improvement for Training Infrastructure},
  author={Tian, Yuchuan and Mei, Haocheng and Yuan, Ye and Xu, Chao and Li, Boxun and Dai, Guohao and Han, Kai and Chen, Allen and Wang, Yunhe and Wang, Yu},
  journal={arXiv preprint arXiv:2611.11558},
  year={2026}
}

@article{xu2026seis,
  title={{SEIS}: Self-Evolving Inference Systems},
  author={Xu, Zhen and Liu, Jingyu and Li, Zongze and Rabbani, Tahseen and Zhang, Ce},
  journal={arXiv preprint arXiv:2610.04646},
  year={2026}
}

@article{pan2026harnesspro,
  title={{HarnessPro}: Recursive Harness Self-Improvement with Pareto Optimization for Performance-Cost Trade-offs},
  author={Pan, Zhuoshi and Feng, ZhiYuan and Cen, Yukuo and Lin, Honglin and Lu, Junru and Chen, Zhongxia and Yang, Shuo and Zhao, H. Vicky and Tang, Jie},
  journal={arXiv preprint arXiv:2610.26770},
  year={2026}
}

@article{deng2026infradev,
  title={{InfraDev}: Can Coding Agents Develop {AI} Infrastructure, and How Can We Tell?},
  author={Deng, Yangshen and Ruan, Jiaqi and Huang, Yeqi and Lau, Nick and Sheng, Guangming and Mai, Luo},
  journal={arXiv preprint arXiv:2610.36589},
  year={2026}
}

@article{novikov2025alphaevolve,
  title={{AlphaEvolve}: A Coding Agent for Scientific and Algorithmic Discovery},
  author={Novikov, Alexander and V{\~u}, Ng{\^a}n and Eisenberger, Marvin and Dupont, Emilien and Huang, Po-Sen and Wagner, Adam Zsolt and Shirobokov, Sergey and Kozlovskii, Borislav and Ruiz, Francisco J. R. and Mehrabian, Abbas and Kumar, M. Pawan and See, Abigail and Chaudhuri, Swarat and Holland, George and Davies, Alex and Nowozin, Sebastian and Kohli, Pushmeet and Balog, Matej},
  journal={arXiv preprint arXiv:2506.13131},
  year={2025}
}

@article{romera2024funsearch,
  title={Mathematical Discoveries from Program Search with Large Language Models},
  author={Romera-Paredes, Bernardino and Barekatain, Mohammadamin and Novikov, Alexander and Balog, Matej and Kumar, M. Pawan and Dupont, Emilien and Ruiz, Francisco J. R. and Ellenberg, Jordan S. and Wang, Pengming and Fawzi, Omar and Kohli, Pushmeet and Fawzi, Alhussein},
  journal={Nature},
  volume={625},
  pages={468--475},
  year={2024}
}

@article{zhang2025dgm,
  title={Darwin {G\"odel} Machine: Open-Ended Evolution of Self-Improving Agents},
  author={Zhang, Jenny and Hu, Shengran and Lu, Cong and Lange, Robert and Clune, Jeff},
  journal={arXiv preprint arXiv:2505.22954},
  year={2025}
}

@article{zhang2025aflow,
  title={{AFlow}: Automating Agentic Workflow Generation},
  author={Zhang, Jiayi and Xiang, Jinyu and Yu, Zhaoyang and Teng, Fengwei and Chen, Xionghui and Chen, Jiaqi and Zhuge, Mingchen and Cheng, Xin and Hong, Sirui and Wang, Jinlin and Zheng, Bingnan and Liu, Bang and Luo, Yuyu and Wu, Chenglin},
  journal={International Conference on Learning Representations (ICLR)},
  year={2025}
}

@article{ouyang2025kernelbench,
  title={{KernelBench}: Can {LLMs} Write Efficient {GPU} Kernels?},
  author={Ouyang, Anne and Guo, Simon and Arora, Simran and Zhang, Alex L. and Hu, William and R{\'e}, Christopher and Mirhoseini, Azalia},
  journal={arXiv preprint arXiv:2502.10517},
  year={2025}
}

@inproceedings{kwon2023vllm,
  title={Efficient Memory Management for Large Language Model Serving with {PagedAttention}},
  author={Kwon, Woosuk and Li, Zhuohan and Zhuang, Siyuan and Sheng, Ying and Zheng, Lianmin and Yu, Cody Hao and Gonzalez, Joseph and Zhang, Hao and Stoica, Ion},
  booktitle={Proceedings of the 29th Symposium on Operating Systems Principles (SOSP)},
  pages={611--626},
  year={2023}
}

@inproceedings{zheng2024sglang,
  title={{SGLang}: Efficient Execution of Structured Language Model Programs},
  author={Zheng, Lianmin and Yin, Liangsheng and Xie, Zhiqiang and Sun, Chuyue and Huang, Jeff and Yu, Cody Hao and Cao, Shiyi and Kozyrakis, Christos and Stoica, Ion and Gonzalez, Joseph E. and Barrett, Clark and Sheng, Ying},
  booktitle={Advances in Neural Information Processing Systems (NeurIPS)},
  year={2024}
}

@inproceedings{zhong2024distserve,
  title={{DistServe}: Disaggregating Prefill and Decoding for Goodput-Optimized Large Language Model Serving},
  author={Zhong, Yinmin and Liu, Shengyu and Chen, Junda and Hu, Jianbo and Zhu, Yibo and Liu, Xuanzhe and Jin, Xin and Zhang, Hao},
  booktitle={18th USENIX Symposium on Operating Systems Design and Implementation (OSDI)},
  pages={193--210},
  year={2024}
}

@inproceedings{agrawal2024sarathi,
  title={Taming Throughput-Latency Tradeoff in {LLM} Inference with {Sarathi-Serve}},
  author={Agrawal, Amey and Kedia, Nitin and Panwar, Ashish and Mohan, Jayashree and Kwatra, Nipun and Gulavani, Bhargav S. and Tumanov, Alexey and Ramjee, Ramachandran},
  booktitle={18th USENIX Symposium on Operating Systems Design and Implementation (OSDI)},
  pages={117--134},
  year={2024}
}

@inproceedings{qin2025mooncake,
  title={{Mooncake}: A {KVCache}-Centric Disaggregated Architecture for {LLM} Serving},
  author={Qin, Ruoyu and Li, Zheming and He, Weiran and Zhang, Mingxing and Wu, Yongwei and Zheng, Weimin and Xu, Xinran},
  booktitle={23rd USENIX Conference on File and Storage Technologies (FAST)},
  year={2025}
}

@article{ye2025flashinfer,
  title={{FlashInfer}: Efficient and Customizable Attention Engine for {LLM} Inference Serving},
  author={Ye, Zihao and Chen, Lequn and Lai, Ruihang and Lin, Wuwei and Zhang, Yineng and Wang, Stephanie and Chen, Tianqi and Kasikci, Baris and Grover, Vinod and Krishnamurthy, Arvind and Ceze, Luis},
  journal={Proceedings of Machine Learning and Systems (MLSys)},
  year={2025}
}

@inproceedings{li2024eagle2,
  title={{EAGLE-2}: Faster Inference of Language Models with Dynamic Draft Trees},
  author={Li, Yuhui and Wei, Fangyun and Zhang, Chao and Zhang, Hongyang},
  booktitle={Proceedings of the 2024 Conference on Empirical Methods in Natural Language Processing (EMNLP)},
  year={2024}
}

@article{hu2024adas,
  title={Automated Design of Agentic Systems},
  author={Hu, Shengran and Lu, Cong and Clune, Jeff},
  journal={arXiv preprint arXiv:2408.08435},
  year={2024}
}

@article{shah2024flashattention3,
  title={{FlashAttention-3}: Fast and Accurate Attention with Asynchrony and Low-Precision},
  author={Shah, Jay and Bikshandi, Ganesh and Zhang, Ying and Thakkar, Vijay and Ramani, Pradeep and Dao, Tri},
  journal={Advances in Neural Information Processing Systems (NeurIPS)},
  year={2024}
}

@article{sweserve2026,
  title={{SWE-Serve}: Benchmarking Agentic Engineering for Production Inference Serving},
  author={Williams, Jennifer and Farris, Dave and Farris, Jeff and Jiao, Jiantao},
  journal={arXiv preprint arXiv:2609.26777},
  year={2026}
}

@article{batchinvariance2026,
  title={God Does Not Play Dice: Enforcing Batch Invariance in Agentic Kernel Generation},
  author={Bao, Youwei and Wang, Chengpeng and Chen, Simin},
  journal={arXiv preprint arXiv:2610.36623},
  year={2026}
}

@article{cannbot2026,
  title={{CANNBot-CAKE}: Collaborative Agentic Kernel Evolution for {Ascend NPU}},
  author={Pan, Deng and Gao, Xue-Jian and Fan, Junyi and Du, Bin and Li, Jiasheng and Chen, Xinxian and Chang, Nok Yan and Li, Xinlin and Zheng, Lingchao and Li, Jun and Fan, Yuwei},
  journal={arXiv preprint arXiv:2610.31034},
  year={2026}
}

@article{lange2025aicuda,
  title={The {AI CUDA Engineer}: Agentic {CUDA} Kernel Discovery, Optimization and Composition},
  author={Lange, Robert Tjarko and Prasad, Aaditya and Sun, Qi and Faldor, Maxence and Tang, Yujin and Ha, David},
  journal={arXiv preprint arXiv:2502.13137},
  year={2025}
}

@article{li2025tritonbench,
  title={{TritonBench}: Benchmarking Large Language Model Capabilities for Generating {Triton} Operators},
  author={Li, Jianling and Li, Shangzhan and Gao, Zhenye and Shi, Qi and Li, Yuxuan and Wang, Zefan and Huang, Jiacheng and Wang, Haojie and Wang, Jianrong and Han, Xu and Liu, Zhiyuan and Sun, Maosong},
  journal={arXiv preprint arXiv:2502.14752},
  year={2025}
}

@inproceedings{jimenez2024swebench,
  title={{SWE-bench}: Can Language Models Resolve Real-World {GitHub} Issues?},
  author={Jimenez, Carlos E. and Yang, John and Wettig, Alexander and Yao, Shunyu and Pei, Kexin and Press, Ofir and Narasimhan, Karthik},
  booktitle={International Conference on Learning Representations (ICLR)},
  year={2024}
}

@inproceedings{zheng2020ansor,
  title={{Ansor}: Generating High-Performance Tensor Programs for Deep Learning},
  author={Zheng, Lianmin and Jia, Chengfan and Sun, Minmin and Wu, Zhao and Yu, Cody Hao and Haj-Ali, Ameer and Wang, Yida and Yang, Jun and Zhuo, Danyang and Sen, Koushik and Gonzalez, Joseph E. and Stoica, Ion},
  booktitle={14th USENIX Symposium on Operating Systems Design and Implementation (OSDI)},
  pages={863--879},
  year={2020}
}

@article{wu2026rsinfer,
  title={{RSInfer}: Re-architecting {LLM} Serving Engines for Fast, Safe, and Accountable Self-Improvement},
  author={Wu, Tianyuan and Gao, Wei and Fan, Ruibo and Chang, Chaokun and Lu, Hanfeng and Tao, Yuechen and Yu, Yinghao and Wang, Wei},
  journal={arXiv preprint arXiv:2612.05815},
  year={2026}
}

@article{kamahori2026vibeserve,
  title={{VibeServe}: Can {AI} Agents Build Bespoke {LLM} Serving Systems?},
  author={Kamahori, Keisuke and Li, Shihang and Peter, Simon and Kasikci, Baris},
  journal={arXiv preprint arXiv:2605.06068},
  year={2026}
}

@article{liu2026fleetrsi,
  title={{FleetRSI}: Scaling Recursive Self-Improvement for {LLM} Serving via Agent-{GPU} Disaggregation},
  author={Liu, Yifei and Pan, Junbin and Wu, Juntong and Chen, Junyi and Zhao, Haiyuan and Chen, Xiaoxu and Chen, Weihang},
  journal={arXiv preprint arXiv:2612.16214},
  year={2026}
}

@article{gao2026infrabench,
  title={{InfraBench}: Evaluating Infrastructure Agents Across Layers, Lifecycle, and Risk},
  author={Gao, Yuan and Yang, Zeren and Li, Junnan and Zhong, Wanxiang and Dajani, Ahmed and Zheng, Mai and Arpaci-Dusseau, Andrea C. and Arpaci-Dusseau, Remzi H.},
  journal={arXiv preprint arXiv:2608.11234},
  year={2026}
}
}

\clearpage
\appendix
\section{Contributors}
\label{app:contributors}

\noindent
\mbox{Juntong Wu$^{1,2,*,\ddagger,\dagger}$,}\hspace{0.6em}
\mbox{Junyi Chen$^{1,3,*,\dagger}$,}\hspace{0.6em}
\mbox{Yifei Liu$^{1}$,}\hspace{0.6em}
\mbox{Rongqian Wang$^{1}$,}\hspace{0.6em}
\mbox{Xuwei Li$^{1}$,}\hspace{0.6em}
\mbox{Hao Zeng$^{1}$,}\\[2pt]
\mbox{Junbin Pan$^{1}$,}\hspace{0.6em}
\mbox{Siqi Fan$^{1,4}$,}\hspace{0.6em}
\mbox{Minghao Li$^{1}$,}\hspace{0.6em}
\mbox{Liujie Zhang$^{1}$,}\hspace{0.6em}
\mbox{Xianwei Zhao$^{1}$,}\hspace{0.6em}
\mbox{Weihang Chen$^{1,\dagger}$}

\vspace{4pt}
\noindent
{\small\raggedright
$^{1}$Xiaohongshu Inc.\quad
$^{2}$Peking University\quad
$^{3}$Shanghai Jiao Tong University\\[2pt]
$^{4}$University of Electronic Science and Technology of China\\[3pt]
$^{*}$Equal contribution.\quad
$^{\ddagger}$Project lead.\\[2pt]
$^{\dagger}$Corresponding authors: \mbox{Juntong Wu (\texttt{wujt@stu.pku.edu.cn}),} \mbox{Junyi Chen (\texttt{junyi.chen@sjtu.edu.cn}),} \mbox{Weihang Chen (\texttt{chenjinzhi@xiaohongshu.com}).}
\par}

\section{Modular Agent Workflow Primitives and Verification Tiers}
\label{app:ledger}

\cref{tab:wf_stages} summarizes the modular execution primitives composed and customized across per-agent inner-loop workflows (\cref{sec:wf_seven_stage}), \cref{tab:app_tiers} reports empirical verification latency across execution tiers under an identical traffic harness, and \cref{tab:app_roles} summarizes proposal activity across specialist roles.

\begin{table}[!ht]
  \centering
  \caption{\textbf{Modular execution primitives composed across customizable domain-agent workflows.}}
  \label{tab:wf_stages}
  \small
  \setlength{\tabcolsep}{7.0pt}
  \begin{tabular}{@{}llp{0.68\textwidth}@{}}
    \toprule
    \textbf{Primitive} & \textbf{Executor} & \textbf{Core Responsibility in Domain-Specific Agent Streams} \\
    \midrule
    \textbf{Profiler} & Runtime & Collect or reuse hardware telemetry, queue/KV traces, and AST-indexed code digests. \\
    \textbf{Analyze} & Solver LLM & Diagnose domain bottlenecks and retrieve matching hardware-scoped experience rules. \\
    \textbf{Implement} & Solver LLM & Synthesize configuration/topology plans or in-engine kernel, graph, and scheduler patches. \\
    \textbf{Apply} & Runtime & Enforce engine-only sandbox permissions, compile asynchronously on CPU, and hot-apply. \\
    \textbf{Measure} & Runtime & Run end-to-end numerical fidelity verification and full-traffic serving benchmarks. \\
    \textbf{Review} & Solver LLM & Audit empirical deltas against the hypothesis and record causal failure or gain notes. \\
    \textbf{Decide} & Runtime & Commit verified monotonic speedups to the frontier or transactionally rollback. \\
    \bottomrule
  \end{tabular}
\end{table}

\begin{table}[!ht]
  \centering
  \caption{\textbf{Strictly ordered verification latency breakdown across execution tiers in \sysname{}.}}
  \label{tab:app_tiers}
  \small
  \setlength{\tabcolsep}{5.6pt}
  \resizebox{\textwidth}{!}{%
  \begin{tabular}{@{}lccccc@{}}
    \toprule
    \textbf{Verification Tier (Ordered 1 $\rightarrow$ 3)} & \textbf{Update / Boot (s)} & \textbf{Benchmark Sweep (s)} & \textbf{Median Total (s)} & \textbf{P25--P75 Total (s)} & \textbf{Speedup vs.\ Cold} \\
    \midrule
    Async CPU Preflight Filter & $0.00$ (Async CPU) & $0.00$ (Pre-GPU) & $\mathbf{0.01}$ & $0.01$--$0.02$ & $0$\,s GPU Wait \\
    Tier-1 Policy Hot-Refresh & $0.08$ ($0.01$--$0.16$) & $18.23$ & $\mathbf{18.31}$ & $11.53$--$28.40$ & $\mathbf{10.3\times}$ \\
    Tier-2 Code \& Graph Hot-Swap & $2.14$ ($1.54$--$6.63$) & $22.36$ & $\mathbf{24.50}$ & $19.80$--$35.42$ & $\mathbf{7.7\times}$ \\
    Tier-3 Cached Fast Restart & $31.40$ ($0.79$\,s IPC) & $21.80$ & $\mathbf{53.20}$ & $46.10$--$62.40$ & $\mathbf{3.5\times}$ \\
    Uncached Cold Disk Reload & $143.10$ ($53.0$--$165.4$) & $45.21$ & $188.31$ & $138.06$--$290.27$ & $1.0\times$ \\
    \bottomrule
  \end{tabular}%
  }
\end{table}

\begin{table}[!ht]
  \centering
  \caption{\textbf{Proposal activity and accepted lossless commits across specialist roles in the six controlled online serving runs (\cref{tab:online_results}).}}
  \label{tab:app_roles}
  \small
  \setlength{\tabcolsep}{7.5pt}
  \begin{tabular}{@{}llcccc@{}}
    \toprule
    \textbf{Specialist Role} & \textbf{Target Engine Domain} & \textbf{Submitted} & \textbf{GPU Trials} & \textbf{Accepted} & \textbf{Peak Step Speedup} \\
    \midrule
    \texttt{global\_coordinator} & Cross-Layer \& DP Routing & $214$ & $182$ & $\mathbf{35}$ & $2.07\times$ \\
    \texttt{spec\_graph} & Static Graph \& SpecDecode & $154$ & $108$ & $\mathbf{17}$ & $2.67\times$ \\
    \texttt{schedule} & Batching \& Scheduler Code & $160$ & $118$ & $\mathbf{14}$ & $1.35\times$ \\
    \texttt{comm\_compile} & Collectives \& Compilation & $113$ & $84$ & $\mathbf{13}$ & $3.35\times$ \\
    \texttt{kernel\_attn} & Attention \& Verify Kernels & $91$ & $63$ & $\mathbf{9}$ & $1.11\times$ \\
    \texttt{pd\_kv\_transport} & Disaggregated KV Transport & $18$ & $14$ & $\mathbf{3}$ & $1.04\times$ \\
    \texttt{model\_layer} & Multi-Step Forward Graph & $66$ & $44$ & $\mathbf{2}$ & $1.38\times$ \\
    \texttt{kernel\_moe} & MoE Routing (Auto-Pruned) & $82$ & $54$ & $0$ & $1.00\times$ \\
    \texttt{kernel\_norm} & Fused Norm (Auto-Pruned) & $7$ & $5$ & $0$ & $1.00\times$ \\
    \bottomrule
  \end{tabular}
\end{table}

\section{Derivation of Closed-Queueing Accelerator Utilization}
\label{app:queueing}

We model $M$ asynchronous specialist agents sharing a single exclusive GPU/NPU verification server as an $M/M/1//M$ finite-source closed queueing network. Each agent thinks and compiles on CPU at rate $\lambda = 1 / T_{\text{think}}$ when not waiting at the GPU server, and the GPU server validates one candidate at a time at rate $\mu = 1 / T_{\text{eval}}$. Let $\rho = \lambda / \mu = T_{\text{eval}} / T_{\text{think}}$ denote the per-agent service intensity, and let $k \in \{0, 1, \dots, M\}$ denote the number of proposals queued or executing at the GPU server.

By local balance between states $k-1$ and $k$, $(M - k + 1)\lambda P_{k-1} = \mu P_k$, which yields:
\begin{equation}
  P_k = \frac{M!}{(M - k)!}\,\rho^k P_0, \qquad k = 0, 1, \dots, M.
\end{equation}
Normalizing $\sum_{k=0}^{M} P_k = 1$ gives the idle server probability:
\begin{equation}
  P_0(M, \rho) = \left[ \sum_{k=0}^{M} \frac{M!}{(M - k)!}\,\rho^k \right]^{-1}.
\end{equation}
Steady-state accelerator utilization is therefore $U(M, \rho) = 1 - P_0(M, \rho)$. Setting $M=1$ recovers $U(1, \rho) = \rho / (1 + \rho)$, proving that any sequential single-agent RSI loop suffers an irreducible idle bubble fraction of $1 / (1 + \rho)$ ($\ge 80\%$ whenever $T_{\text{think}} \ge 4 T_{\text{eval}}$). Combined with three-tier hot-swapping and resident caching, which compress expected GPU occupation from $T_{\text{cold}}$ to $\mathbb{E}[T_{\text{GPU}}]$, the effective hypothesis verification rate scales by:
\begin{equation}
  S_{\text{total}} = \frac{U(M, \rho_{\text{hot}})}{U(1, \rho_{\text{cold}})} \cdot \frac{T_{\text{cold}}}{\mathbb{E}[T_{\text{GPU}}]},
\end{equation}
accounting for the \rev{up to $5.8\times$} wall-clock convergence speedups observed across clusters.

\FloatBarrier
\section{Summary of Outer-Loop Workflow Evolution and Scoped Memory}
\label{app:workflow_evolution}

\cref{tab:app_wf_generations} summarizes the milestone workflow generations audited across \texttt{Exp 1}--\texttt{Exp 9} and \texttt{v9} from a frozen \rev{$8\times$ GPU-HM} \texttt{DS-V4.1} baseline ($1{,}125.9$\,tok/s), alongside the 20-round memory ablation on \rev{$8\times$ GPU-HM} \texttt{Qwen-Next}.

\begin{table}[!ht]
  \centering
  \caption{\textbf{Milestone outer-loop workflow evolution ledger and scoped memory ablation.} Regressing branches (\emph{Reject}) revert immediately to the best verified workflow anchor (\emph{Accept}).}
  \label{tab:app_wf_generations}
  \small
  \setlength{\tabcolsep}{7.2pt}
  \begin{tabular}{@{}llcccc@{}}
    \toprule
    \textbf{Generation} & \textbf{Key Outer-Loop Workflow Upgrade} & \textbf{Speedup} & \textbf{Tokens} & \textbf{Time} & \textbf{Verdict} \\
    \midrule
    \texttt{Exp 1} (\texttt{v1}) & Initial baseline workflow (stalls on redundant checks) & $1.51\times$ & $28.6$\,M & $73$\,m & Accept \\
    \texttt{Exp 3} (\texttt{v3}) & Remove \emph{Review} stage (loses causal attribution) & $1.14\times$ & $162.2$\,M & $165$\,m & Reject $\rightarrow$ \texttt{v1} \\
    \texttt{Exp 5} (\texttt{v5}) & Restore \emph{Review} + stage-cost \& target digest & $1.90\times$ & $140.2$\,M & $136$\,m & \textbf{Accept} \\
    \texttt{Exp 6/8} & Overly rigid JSON macro schema (blocks MoE) & $1.80\times$ & $98.3$\,M & $146$\,m & Reject $\rightarrow$ Anchor \\
    \rowcolor{SoftGreen}\textbf{\texttt{Exp 7} (\texttt{v7})} & \textbf{AST factory index + cross-rank spread (20R)} & $\mathbf{2.49\times}$ & $\mathbf{94.4}$\,\textbf{M} & $\mathbf{130}$\,\textbf{m} & \textbf{Accept (Pareto)} \\
    \texttt{Exp 9} & Extended 100-round run on promoted \texttt{v7} & $4.04\times$ & $164.5$\,M & $512$\,m & \textbf{Accept} \\
    \rowcolor{SoftGreen}\textbf{\texttt{Gen v9.1}} & \textbf{Macro-before-micro gate + compaction (25R)} & $\mathbf{4.10\times}$ & $\mathbf{98.7}$\,\textbf{M} & $\mathbf{121}$\,\textbf{m} & \textbf{Accept ($0\%$ Stall)} \\
    \midrule
    \emph{No-KB} & Cold memory start on \rev{$8\times$ GPU-HM} \texttt{Qwen-Next} & $1.66\times$ & $144.0$\,M & $131$\,m & Baseline \\
    \rowcolor{SoftBlue}\textbf{\emph{With-KB}} & \textbf{Atomic prerequisite-tagged scoped Markdown KB} & $\mathbf{1.66\times}$ & $\mathbf{37.1}$\,\textbf{M} & $\mathbf{101}$\,\textbf{m} & $\mathbf{3.88\times}$ \textbf{Token Eff.} \\
    \bottomrule
  \end{tabular}
\end{table}

\textbf{Design Takeaways from Outer-Loop Evolution.}
Two concise principles govern effective experience accumulation across hardware platforms. First, experience entries must be stored as \emph{atomic, prerequisite-tagged rules} rather than bundled multi-knob transcripts: bundling unrelated flags causes a minor regression in one knob to trigger full-bundle rejection, masking high-value sub-components. Second, experience memory must be \emph{strictly keyed by accelerator architecture} because identical operator kernels invert their performance sign across contrasting compute-to-memory rooflines (for instance, quantized sparse attention and Triton linear-attention kernels accelerate compute-bound \texttt{H20} yet regress on compute-rich \rev{\texttt{GPU-HM}}).

\clearpage
\section{Itemized 950DT Optimization Ledger}
\label{app:950dt_ledger}

\cref{tab:app_950dt_ledger} itemizes all $23$ accepted lossless optimizations autonomously synthesized and promoted by \sysname{} across the five-stage $0.50 \rightarrow 9.60$\,QPS ($19.2\times$) evolution on $16\times$ Ascend 950DT (\texttt{Qwen-VL}, \cref{fig:950dt_full_showcase}).

\begin{table}[!ht]
  \centering
  \caption{\textbf{Complete 23-milestone autonomous lossless optimization ledger on $16\times$ Ascend 950DT (\texttt{Qwen-VL}, $0.50 \rightarrow 9.60$\,QPS, $19.2\times$).}}
  \label{tab:app_950dt_ledger}
  \footnotesize
  \setlength{\tabcolsep}{5.2pt}
  \renewcommand{\arraystretch}{1.06}
  \begin{tabular}{@{}lp{0.61\textwidth}l@{}}
    \toprule
    \textbf{ID (Round)} & \textbf{Autonomous Engine / System Optimization} & \textbf{Verified Gain} \\
    \midrule
    M01 (\texttt{R6})   & Asynchronous multimodal image decoding and host pre-processing pipeline overlap. & $0.50 \rightarrow 0.54$\,QPS ($+8.0\%$) \\
    M02 (\texttt{R11})  & Reuse pre-computed sparse attention indexer buffers across adjacent layers. & $0.54 \rightarrow 0.57$\,QPS ($+5.6\%$) \\
    M03 (\texttt{R16})  & Enable block-sparse NPU attention dispatch for \rev{$\sim\!40$\,K} long-context prefill. & $0.57 \rightarrow 0.72$\,QPS ($+26.3\%$) \\
    M04 (\texttt{R20})  & Switch causal prefill branches to fused native NPU attention operator. & $0.72 \rightarrow 0.76$\,QPS ($+5.6\%$) \\
    M05 (\texttt{R24})  & Symmetric $8\text{P}:8\text{D}$ prefill--decode disaggregation with attention head folding. & $0.76 \rightarrow 1.02$\,QPS ($+34.2\%$) \\
    M06 (\texttt{R28})  & Enable $K\!=\!3$ multi-token prediction (MTP) speculative decoding on decode pool. & $1.02 \rightarrow 1.15$\,QPS ($+12.7\%$) \\
    M07 (\texttt{R34})  & Rebalance to asymmetric $12\text{P}:4\text{D}$ ($6\times\text{P}2 + 1\times\text{D}4$) topology, eliminating DP lockstep \& $32$\,K chunk splits. & $1.15 \rightarrow 2.62$\,QPS ($\mathbf{+127.8\%}$) \\
    M08 (\texttt{R41})  & $\text{TP}\!=\!2$ sharded sparse lightning indexer with geometric slicing for query-sparse prefill. & $2.62 \rightarrow 2.75$\,QPS ($+5.0\%$) \\
    M09 (\texttt{R48})  & Prefix-stabilized Jinja template \rev{eliminating cross-turn prefix drift ($>10\times$ follow-up prefill speedup)}. & $2.75 \rightarrow 3.34$\,QPS ($\mathbf{+21.5\%}$) \\
    M10 (\texttt{R55})  & Zero-sync \texttt{FastTopK} decode sampling paired with Triton short-convolution kernel. & $3.34 \rightarrow 3.62$\,QPS ($+8.4\%$) \\
    M11 (\texttt{R63})  & Hybrid KV/GDN tail-block prefix cache protection and dual-anchor Mamba state checkpointing. & $3.62 \rightarrow 4.68$\,QPS ($\mathbf{+29.3\%}$) \\
    M12 (\texttt{R71})  & Lossless $\text{MTP}\!=\!4$ speculative decoding (BF16 \texttt{lm\_head}) with $29$-bucket NPU \texttt{StaticKernel} graphs. & $4.68 \rightarrow 5.90$\,QPS ($\mathbf{+26.1\%}$) \\
    M13 (\texttt{R79})  & Online \texttt{W8A8\_MXFP8} fusion across $144$ GDN input projections, saving $1.6$\,GiB HBM/card. & $5.90 \rightarrow 6.25$\,QPS ($+5.9\%$) \\
    M14 (\texttt{R87})  & Native CANN token-head-dim \texttt{npu\_chunk\_gated\_delta\_rule} kernel eliminating layout transposes ($109 \rightarrow 55$\,ms). & $6.25 \rightarrow 7.25$\,QPS ($\mathbf{+16.0\%}$) \\
    M15 (\texttt{R93})  & Four-stream merged normalization Triton kernel for \texttt{Hyper-Connections} residual paths. & $7.25 \rightarrow 7.60$\,QPS ($+4.8\%$) \\
    M16 (\texttt{R101}) & Eliminate $48$-layer \texttt{\_eager\_sp\_shard}, false-positive \texttt{tail\_pad}, and GDN zero-allocations ($-58.7$\,GB/step). & $7.60 \rightarrow 7.88$\,QPS ($+3.7\%$) \\
    M17 (\texttt{R109}) & Pack $48$-layer MoE router metadata into single \texttt{uint8} \texttt{all\_gather} ($48\times$ fewer HCCL collectives). & $7.88 \rightarrow 8.05$\,QPS ($+2.2\%$) \\
    M18 (\texttt{R117}) & Unlock \texttt{max\_num\_seqs=2} lossless prefill co-batching via $3$-branch indexer \& sliding-window Triton conv. & $8.05 \rightarrow 8.20$\,QPS ($+1.9\%$) \\
    M19 (\texttt{R125}) & Work-conserving Shortest-Remaining-Processing-Time (SRPT) scheduling + disjoint $48$-core NUMA pinning. & $8.20 \rightarrow 8.60$\,QPS ($+4.9\%$) \\
    M20 (\texttt{R133}) & Zero-copy $1$-byte ZMQ multimodal placeholder (\rev{$\sim\!10\times$ faster IPC prep}) + co-batch unlock. & $8.60 \rightarrow 9.00$\,QPS ($+4.7\%$) \\
    M21 (\texttt{R141}) & Unmasked in-place \texttt{2D 5$\times$512} Triton \texttt{Hyper-Connections} ($99\%$ HBM roofline) + \rev{expanded HBM KV pool}. & $9.00 \rightarrow 9.20$\,QPS ($+2.2\%$) \\
    M22 (\texttt{R149}) & Fused native \texttt{RMSNormGated}/\texttt{GemmaRMSNorm} dispatch, $48$-layer \texttt{MRoPE} cache, and persistent workspace. & $9.20 \rightarrow 9.40$\,QPS ($+2.2\%$) \\
    M23 (\texttt{R157}) & \rev{Host DDR5 L2 shared ViT feature cache ($\sim\!100$\,GiB) + anti-interference deep-turn priority fast-lane}. & $9.40 \rightarrow \mathbf{9.60}$\,\textbf{QPS} ($\mathbf{19.2\times}$) \\
    \bottomrule
  \end{tabular}
\end{table}

\section{Representative Autonomous Engine Source Patches}
\label{app:patches}

Listings~\ref{lst:ascend_patch}--\ref{lst:indexer_sync_patch} present three verbatim in-engine source patches autonomously synthesized and verified lossless ($\overline{\Delta p}=0.0000$) by \sysname{} across \texttt{vLLM-Ascend} and \texttt{SGLang}.

\begin{lstlisting}[style=cleanpatch, language=Python, caption={Autonomous scheduler fast-path patch on $16\times$ Ascend 910C (\texttt{vLLM-Ascend}, $+35.3\%$ single-commit speedup).}, label={lst:ascend_patch}]
@classmethod
def from_request(cls, request: Request, block_ids: tuple[list[int], ...]) -> "NewRequestData":
    # Bottleneck: vLLM deep-copies multimodal containers per scheduled request, even for text-only traffic.
    # RedRSI-Serve Fix: Bypass multimodal deep-copy allocation when request.mm_features is empty.
    if not request.mm_features:
        return cls(
            req_id=request.request_id,
            prompt_token_ids=request.prompt_token_ids,
            mm_kwargs=[], mm_hashes=[], mm_positions=[],  # Zero-allocation empty placeholders
            sampling_params=request.sampling_params,
            block_ids=block_ids,
            num_computed_tokens=request.num_computed_tokens,
            lora_request=request.lora_request,
        )
    # Standard multimodal path preserved when vision/audio features are present...
\end{lstlisting}

\noindent\begin{minipage}{\textwidth}
\begin{lstlisting}[style=cleanpatch, language=Python, caption={Autonomous speculative proposer buffer preallocation patch on $16\times$ Ascend 910C (\texttt{vLLM-Ascend}, $250.5 \rightarrow 256.3$\,tok/s lossless).}, label={lst:spec_proposer_patch}]
# Bottleneck: Re-allocating token_indices_to_sample on NPU every decode step stalls speculative drafting.
# RedRSI-Serve Fix: Preallocate a single max-batch index buffer in __init__ and slice it in-place per step.
def __init__(self, max_num_seqs: int, device: torch.device):
    # Allocated once at engine init and reused across all subsequent speculative decode steps
    self._sample_idx_buf = torch.arange(max_num_seqs, device=device, dtype=torch.int32)

def set_inputs_first_pass(self, num_reqs: int) -> torch.Tensor:
    return self._sample_idx_buf[:num_reqs]  # Zero-allocation bit-exact slice for NPU proposer
\end{lstlisting}
\end{minipage}

\begin{lstlisting}[style=cleanpatch, language=Python, caption={GPU$\rightarrow$CPU stream-sync elimination in \texttt{DS-V4.1} sparse indexer on \rev{$8\times$ GPU-HM} (\texttt{SGLang}, $\overline{\Delta p}=0.0000$).}, label={lst:indexer_sync_patch}]
# Bottleneck: Calling cu_seqlens_ks[-1].item() forced a blocking GPU->CPU stream sync at all 61 layers.
# RedRSI-Serve Fix: Read pre-computed host-resident batch metadata without stalling the CUDA stream.
total_sparse_tokens = forward_batch.total_sparse_kv_tokens  # Already resident on CPU host
if total_sparse_tokens == 0:
    return empty_topk_indices  # Fast zero-token exit with zero device synchronization
# Launch fused top-k sparse indexer directly into preallocated output buffer
topk_indices = fast_sparse_indexer_topk(
    q_idx, k_idx, cu_seqlens_ks, topk=self.index_topk, preallocated_out=self._topk_buf
)
\end{lstlisting}

\section{Additional Long-Horizon Strictly Monotonic Trajectories}
\label{app:more_trajectories}

\begin{figure}[!ht]
  \centering
  \includegraphics[width=0.88\textwidth]{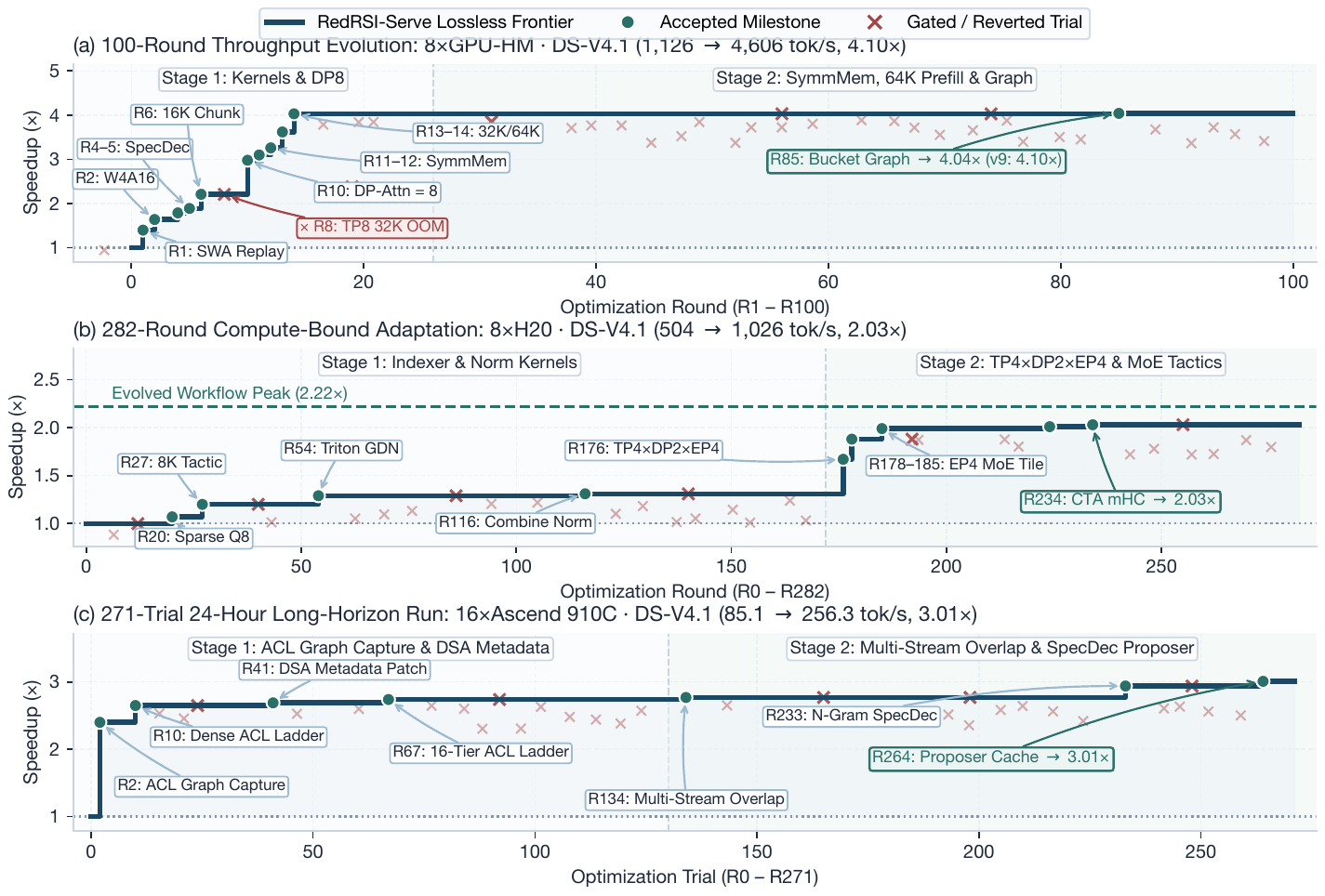}
  \caption{\textbf{Additional strictly monotonic full-row optimization trajectories ($100$--$282$ rounds) with milestone annotations.} \textbf{(a)} 100-round \texttt{DS-V4.1} evolution on \rev{$8\times$ GPU-HM}; \textbf{(b)} 282-round compute-bound \texttt{DS-V4.1} adaptation on $8\times$ H20; and \textbf{(c)} 24-hour ($271$-trial) \texttt{DS-V4.1} continuation on $16\times$ Ascend 910C (extending the $5$\,h controlled frontier of $2.69\times$ in \cref{tab:online_results} to $3.01\times$).}
  \label{fig:app_long_horizon}
\end{figure}

\cref{fig:app_long_horizon} reports three additional $100$--$282$-round monotonic trajectories across GPU clusters (\rev{\texttt{GPU-HM}}, \texttt{H20}) and Huawei Ascend NPUs (\texttt{Ascend 910C}). Across all three clusters, early graph-capture and kernel wins saturate local compute/memory roofs before distributed parallelism restructuring or speculative proposer optimization unlocks a second throughput wave, while fidelity and OOM gates reject invalid trials ($\times$) without breaking monotonicity.

\end{document}